\documentclass[letterpaper, 10 pt, conference]{ieeeconf}  %

\IEEEoverridecommandlockouts                              %

\usepackage{amsmath} %
\usepackage{amssymb}  %
\newtheorem{theorem}{Theorem}      %
\newtheorem{lemma}{Lemma}          %
\newtheorem{proposition}{Proposition} %
\newtheorem{corollary}{Corollary}  %
\newtheorem{assumption}{Assumption} %
\newtheorem{definition}{Definition}%
\newtheorem{remark}{Remark}        %
\usepackage{algorithm}
\usepackage{algpseudocode}
\usepackage{graphicx}
\usepackage{subcaption}
\usepackage[table]{xcolor}
\usepackage{comment}
\usepackage{booktabs}
\usepackage{multirow}
\usepackage{makecell}

\newtheorem{problem}{Problem}

\newcommand{\bremark}{\begin{remark}
\begin{rm}}
\newcommand{\eremark}{ \end{rm}\hfill \rule{1mm}{2mm}
\end{remark} }
\newcommand{\btheorem}{\begin{theorem} \begin{it}}
\newcommand{\etheorem}{\end{it} \hfill \rule{1mm}{2mm}
\end{theorem} }
\newcommand{\blemma}{\begin{lemma} \begin{it} }
\newcommand{\elemma}{ \end{it} \hfill\rule{1mm}{2mm}
\end{lemma} }
\newcommand{\bcorollary}{\begin{corollary} \begin{it} }
\newcommand{\ecorollary}{ \end{it} \hfill\rule{1mm}{2mm}
\end{corollary} }
\newcommand{\bdefinition}{\begin{definition} }
\newcommand{\edefinition}{ \hfill\rule{1mm}{2mm}
\end{definition} }
\newcommand{\bproposition}{\begin{proposition} }
\newcommand{\eproposition}{\hfill \rule{1mm}{2mm}
\end{proposition} }
\newcommand{\bexample}{\begin{example} \begin{rm}}
\newcommand{\eexample}{ \end{rm} \hfill\rule{1mm}{2mm}
\end{example} }

\newcommand{\bassumption}{\begin{assumption} }
\newcommand{\eassumption}{\hfill \rule{1mm}{2mm}
\end{assumption} }

\newcommand{\balgorithm}{\medskip\begin{algorithm} \rm}
\newcommand{\ealgorithm}{ \hfill \rule{1mm}{2mm}\medskip
\end{algorithm} }

\newcommand{\basm}{\begin{assumption} \begin{rm} }
\newcommand{\easm}{ \end{rm} \hfill\rule{1mm}{2mm}
\end{assumption} }

\title{\LARGE \bf
Learning Symbolic Control Barrier Functions for Efficient and Safe Navigation in Geometrically Irregular Environments
}

\author{Lufeng Xu$^{1}$, Bin-Bin Hu$^{2}$, Yuri Kapitanyuk$^{3}$ and Ming Cao$^{1}$%
\thanks{The work was supported in part by the Netherlands Organization for Scientific Research (NWO) through its Talent program (Vici-19902), Knowledge and Innovation Covenant (KIC) ``Collaboration between Humans and Autonomous Systems" (KICH1.VE04.22.002) and the National Growth Fund program (ELSA lab for Technical Industry).}%
\thanks{$^{1}$ Lufeng Xu and Ming Cao are with the Engineering and Technology Institute
Groningen, University of Groningen, 9747 AG Groningen, The Netherlands (\{lufeng.xu, m.cao\}@rug.nl). }%
\thanks{$^{2}$ Bin-Bin Hu is with the School of Artificial Intelligence and Automation, Huazhong University of Science and Technology, Wuhan 430074, China, and the State Key Laboratory of Autonomous Intelligent Unmanned Systems, Beijing 100081, China (binbinhu@hust.edu.cn).}
\thanks{$^{3}$ Yuri Kapitanyuk is a Senior Innovation Engineer with Fugro Innovation \& Technology B.V., 2631 RT Nootdorp, The Netherlands (i.kapitaniuk@fugro.com). }%
}

\begin{document}

\maketitle
\thispagestyle{empty}
\pagestyle{empty}

{
\begin{abstract}

Constructing compact control barrier functions (CBFs) that accurately capture irregular safe regions remains an important yet challenging problem in safe robot navigation. Although learning CBFs from demonstrations can preserve more navigable space than simple geometric approximations, dense datasets can increase training costs and complex learned models can complicate interpretation and implementation in robots with limited computational resources.

To address these challenges, this paper proposes a novel learning methodology that synthesizes explicit and compact CBF expressions by integrating a neighborhood inflation-based data reduction strategy with a Transformer-guided radial basis function (RBF) architecture. The framework consists of four stages. First, empirical safety data are collected, and conditions for safety certification over continuous regions are derived using Lipschitz bounds. Second, the data reduction strategy employs neighborhood inflation to select critical safe states whose adaptive neighborhoods collectively preserve the empirical safe region. This reduces the dataset size without sacrificing safety guarantees. Third, the reinforcement learning method guides a Transformer to select critical RBF centers from a data dictionary, while coefficient optimization completes the symbolic CBF expressions. Finally, the computational efficiency, safety compliance, and reduced geometric conservatism of the synthesized CBFs are validated through high-fidelity simulations and lab-scale experiments with unmanned surface vessels (USVs). 

\end{abstract}
}

\section{INTRODUCTION}

\begin{figure}[!htbp]
\begin{center}
\includegraphics[width=0.48\textwidth]{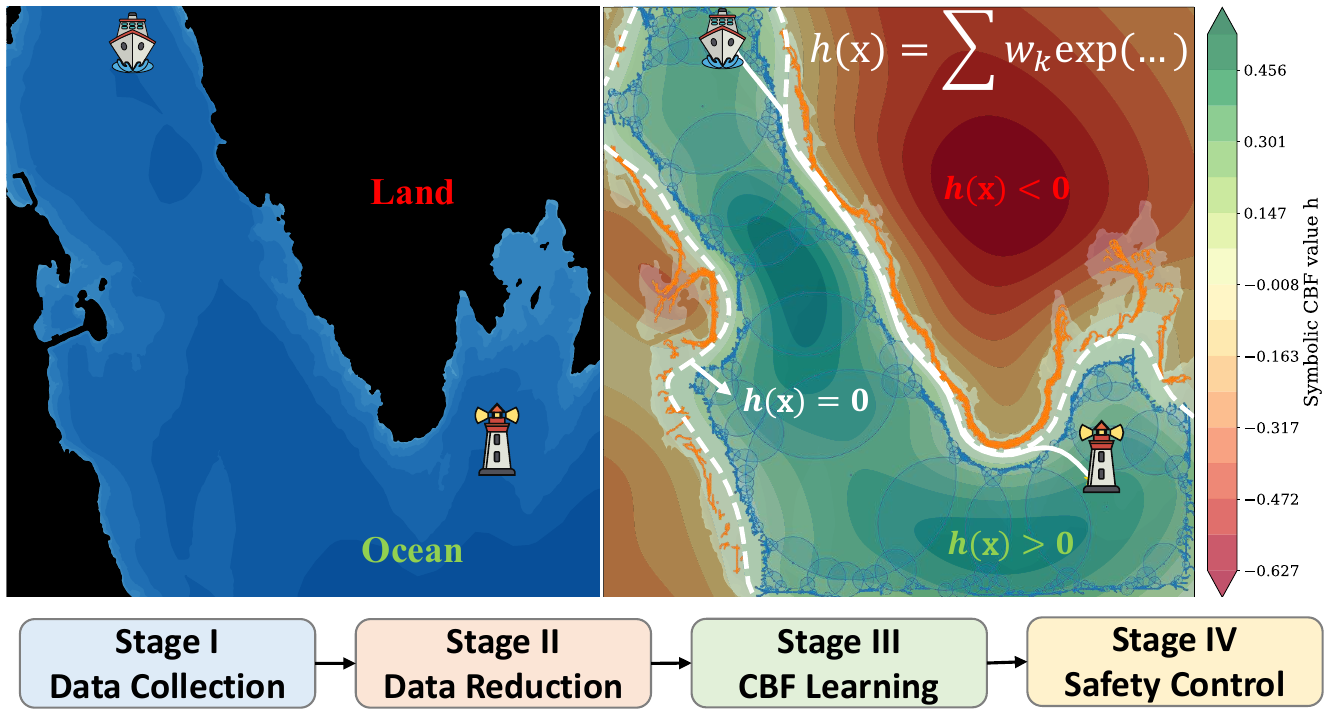}    
\caption{\textbf{Symbolic CBF synthesis and safe navigation using a real maritime map.} \textbf{Left}: A map of a real maritime region in Norway, with land in black and water in blue. \textbf{Right}: The learned CBF $h(\mathbf{x})$ in RBF form and the resulting vessel trajectory. Orange and blue points denote the derived unsafe and safe samples, respectively; translucent blue circles show the adaptively inflated neighborhoods after data reduction. Based on these datasets, an RBF-based symbolic CBF $h(\mathbf{x})$ is synthesized. Red and green regions correspond to $h(\mathbf{x})<0$ and $h(\mathbf{x})>0$, respectively, while the white dashed curve marks $h(\mathbf{x})=0$. The learned CBF controller guides the vessel to the goal along a safe and efficient trajectory. \textbf{Bottom}: The four main stages of the proposed framework.}
\label{overall_result}
\end{center}
\vspace{-6mm}
\end{figure}

Control barrier functions (CBFs) provide an effective framework for enforcing safety constraints in real time during robot navigation~\cite{ames2014control,ames2016control,ames2019control}. In practice, the CBF must represent the intended safe region and satisfy conditions determined by the system dynamics. In maritime environments, irregular coastlines and complex obstacle shapes are difficult to describe analytically, which makes it challenging to construct a valid CBF. Conservative circular or elliptical bounds can simplify CBF construction at the cost of excluding otherwise navigable waters.

Learning CBFs from safe state--input demonstrations can provide more accurate, less conservative descriptions of safe regions~\cite{robey2020learning}. The learning process incorporates the system dynamics through the CBF derivative conditions, so the objective extends beyond geometric approximation. To represent the CBF, existing methods use deep neural networks (DNNs) or random Fourier features (RFFs)~\cite{robey2020learning}. DNNs offer flexible approximation, but their black-box structure makes them difficult to interpret analytically. Alternatively, RFF models yield explicit expressions, but accurate approximation may require many terms, increasing the computational cost of evaluating the CBF. Together, these limitations motivate learning CBFs with compact, analytically transparent expressions.

Another challenge concerns the data requirements for learning CBFs with continuous-region safety guarantees~\cite{robey2020learning}. Larger demonstration datasets can provide richer information for learning more accurate CBFs, but they also increase computational costs and make training more challenging. This creates a contradiction between approximation accuracy and computational efficiency. An effective data reduction method should therefore reduce the number of samples used during optimization while preserving the coverage needed for continuous-region safety certification.

To this end, we propose a learning framework that integrates data reduction via neighborhood inflation with symbolic CBF synthesis using radial basis functions (RBFs). The data-reduction step identifies representative safe samples with adaptive neighborhood radii, reducing the number of constraints imposed during learning. Constructing a compact RBF expression requires both suitable center selection and continuous parameter optimization. We formulate center selection as a sequential search and adopt an autoregressive Transformer that uses self-attention to condition each choice on previously selected indices~\cite{vaswani2017attention}. The Transformer selects RBF centers that define the skeleton of the CBF expression, while continuous optimization determines the remaining parameters. Rewards from the CBF conditions then guide updates to the Transformer's selection policy. Together, these steps yield an explicit analytical expression for the CBF. %

This article extends the conference work of Xu et al.~\cite{xu2026learningsymbolic} by generalizing reduced-data certification to high-order CBFs. In particular, the extended method uses buffer samples to establish the feasibility of the highest-order CBF condition on an open set containing the local safe set. In addition, the two papers use the Transformer for different tasks. The conference paper uses the Transformer to generate expression structures from symbolic tokens, whereas this article uses it to select Gaussian RBF centers from a dictionary. Finally, this article expands the evaluation to include two vessel simulations on real maritime maps, a control period deadline test, and quantitative comparisons with baseline methods.

The main contributions of this paper are summarized as follows:

\begin{itemize}
\item \textbf{Data Reduction via Neighborhood Inflation:} %
We develop an adaptive neighborhood inflation algorithm that reduces the number of safe-sample constraints, then enforces the retained constraints with Lipschitz margins to certify safety over the same empirical safe region.
  
\item \textbf{Symbolic CBF Synthesis:} %
We combine Transformer-guided RBF center selection with parameter optimization to synthesize compact, explicit symbolic CBFs. The formulation incorporates standard CBF and high-order CBF (HOCBF) conditions to handle safety constraints with different relative degrees.

\item \textbf{Validation for Safe and Efficient Navigation:} 
We evaluate the approach in high-fidelity simulations based on real maritime maps and in lab-scale experiments with unmanned surface vessels (USVs). The symbolic CBF controller achieves lower online computation times and shorter collision-free paths than the baseline methods.

\end{itemize}

\textit{Notation:}
Let $\mathbb{R}$ denote the set of real numbers, $\mathbb{R}_{\ge 0}$ the set of non-negative real numbers, $\mathbb{R}^n$ the $n$-dimensional real vector space, and $\mathbb{N}$ the set of non-negative integers. A continuous function $\alpha: \mathbb{R} \to \mathbb{R}$ is said to belong to the extended class $\mathcal{K}_\infty$ if it is strictly increasing, $\alpha(0) = 0$, and $\lim_{r \to \pm\infty} \alpha(r) = \pm\infty$. For a given set $\mathcal{C}$, let $\partial\mathcal{C}$ and $\operatorname{Int} (\mathcal{C})$ denote its boundary and interior, respectively. For a set of state samples $X$, let $\operatorname{bnd} (X)\subseteq X$ denote the subset of samples selected near the boundary of the sampled region. The extraction procedure is given in Algorithm~\ref{alg:safe2unsafe} in the Appendix. The inner product between two vectors $\mathbf{x}, \mathbf{y} \in \mathbb{R}^n$ is denoted by $\langle \mathbf{x}, \mathbf{y} \rangle$. Let $\| \cdot \|$ denote the Euclidean norm, i.e., $\|\mathbf{x}\| = \sqrt{\mathbf{x}^\top \mathbf{x}}$. $\dot\cup$ denotes the disjoint union of sets. For a scalar $z \in \mathbb{R}$, the operators $[\cdot]^+$ and $[\cdot]^-$ are defined as $[z]^+ = \max\{0, z\}$ and $[z]^- = \max\{0, -z\}$, respectively. For a continuously differentiable scalar function
$h:\mathbb{R}^n\to\mathbb{R}$ and a vector field
$f:\mathbb{R}^n\to\mathbb{R}^n$, the Lie derivative of $h$ along
$f$ is defined as
$L_fh(\mathbf{x}):=\nabla h(\mathbf{x})^\top f(\mathbf{x})$.
For a matrix-valued function
$g:\mathbb{R}^n\to\mathbb{R}^{n\times n_u}$, define
$L_gh(\mathbf{x}):=\nabla h(\mathbf{x})^\top g(\mathbf{x})$.
Whenever the required derivatives exist, higher-order Lie
derivatives are defined recursively by $L_f^0h:=h$ and
$L_f^{k+1}h:=L_f(L_f^kh)$, with
$L_gL_f^kh:=\nabla(L_f^kh)^\top g$ for $k\in\mathbb{N}$.

\section{Related Work}
\label{sec:related_work}

Our framework uses demonstrations to synthesize and certify symbolic CBFs. Accordingly, this section reviews two complementary lines of research on (i) data-driven CBF synthesis and certification and (ii) symbolic regression.

\subsection{Learning-Based Synthesis of CBFs}

Robey et al.~\cite{robey2020learning} establish a framework for learning CBFs from expert state--input demonstrations, using Lipschitz bounds to extend sampled safety and dynamical conditions to continuous neighborhoods. Related demonstration-based formulations address model and measurement uncertainties~\cite{lindemann2024learning} and hybrid dynamical systems~\cite{lindemann2021learning}. Wang et al.~\cite{wang2025data} develop optimization-based approaches for learning HOCBFs from offline safe trajectories, with Lipschitz-based verification conditions. In contrast, Wang et al.~\cite{wang2021relative} learn residual terms in higher-order barrier dynamics while retaining a prescribed barrier, rather than synthesizing the barrier itself.

The sample-wise formulation of Robey et al.~\cite{robey2020learning} introduces a computational challenge: dense demonstrations lead to a large number of synthesis constraints. Related efforts address data efficiency through different mechanisms. Dai et al.~\cite{dai2023refinement} use loss-based prioritized experience replay to refine a conservative handcrafted CBF, directing training toward poorly learned samples. Mulagaleti and Del Prete~\cite{mulagaleti2025certification} derive barrier-dependent sampling resolutions for discrete-time CBF certification. Their sample-efficiency mechanism concerns verification rather than compression of the demonstration dataset before synthesis.

Building on Lipschitz-based certification, our method reduces the safe demonstration dataset before CBF/HOCBF learning through greedy neighborhood inflation. It selects a critical subset of safe state--input demonstrations while retaining the unsafe dataset. Under the stated geometric assumptions, the retained neighborhoods preserve the original empirical safe region. Radius-dependent Lipschitz margins then allow the reduced constraints, when satisfied, to certify safety conditions throughout this region. Unlike replay prioritization or certification-oriented sampling, this approach directly reduces the number of safe-sample constraints used for synthesis.

\subsection{Symbolic Regression and Analytical Certificate Synthesis}

Beyond dataset size, the function representation affects the complexity and analytical transparency of the learned CBF. Robey et al.~\cite{robey2020learning} consider both deep neural networks (DNNs) and random Fourier features (RFFs). DNN representations can be difficult to inspect analytically. RFF representations fit coefficients over a fixed collection of randomly generated features; although explicit, large feature expansions can yield lengthy expressions. These considerations motivate compact CBF representations obtained through task-dependent basis-function selection.

Transformer architectures~\cite{vaswani2017attention} have been applied to symbolic mathematics~\cite{lample2019deep} and expression recovery from numerical observations, including SymbolicGPT~\cite{valipour2021symbolicgpt} and end-to-end symbolic regression~\cite{kamienny2022end}. Complementarily, Petersen et al.~\cite{petersen2019deep} train a recurrent expression generator using risk-seeking policy gradients. For stability certification, Alfarano et al.~\cite{alfarano2024global} train Transformers on synthetic system--Lyapunov-function pairs, whereas Zou et al.~\cite{zou2025analytical} combine Transformer-based generation, reinforcement learning, and falsification to discover analytical Lyapunov functions. These advances in symbolic regression and certificate generation motivate our use of a Transformer to synthesize symbolic CBF expressions from safety demonstrations.

Closer to barrier synthesis, Abuaish et al.~\cite{abuaish2023geometry} construct zeroing barrier functions using a two-layer kernel architecture, with a fitting objective focused on geometric separation of safety-labeled states. Our framework instead incorporates both geometric separation and dynamics-dependent CBF/HOCBF conditions evaluated on safe state--input demonstrations. To obtain compact expressions, a Transformer selects critical RBF-center combinations from a data-generated dictionary, while continuous optimization determines the associated parameters. Candidate expressions are evaluated using these safety conditions, and the resulting rewards guide the center-selection policy through risk-seeking policy-gradient updates. Thus, rather than only fitting coefficients over a fixed random feature collection, our method combines basis-function selection with parameter optimization to synthesize compact symbolic CBF expressions.

\section{Preliminaries and Problem Formulation}

\subsection{Definition of CBF}
We consider the nonlinear control-affine system below,
\begin{equation}
\dot{\mathbf{x}}=f(\mathbf{x})+g(\mathbf{x})\mathbf{u},
\label{system dynamic}
\end{equation}
where $\mathbf{x} \in \mathcal{X} \subset \mathbb{R}^{n}$ is the system state, and $\mathbf{u} \in \mathcal{U} \subset \mathbb{R}^{n_u}$ is the control input, with $n$ and $n_u$ denoting the state and input dimensions, respectively. The functions $f: \mathbb{R}^n \rightarrow \mathbb{R}^n$ and $g:\mathbb{R}^n\to\mathbb{R}^{n\times n_u}$ are locally Lipschitz continuous.

Safety for system~\eqref{system dynamic} is specified by the nonempty zero-superlevel set of a continuously differentiable function $h:\mathbb{R}^n\to\mathbb{R}$:
\begin{equation}
\mathcal{C}:=\{\mathbf{x}\in\mathbb{R}^n:h(\mathbf{x})\geq0\}.
\label{set C}
\end{equation}
The set $\mathcal{C}$ is forward invariant if every trajectory initialized in $\mathcal{C}$ remains in $\mathcal{C}$ throughout its interval of existence~\cite{ames2019control}. To address safety constraints with different relative degrees, we introduce the HOCBF formulation.

\begin{definition}[High-Order CBF \cite{xiao2019control}]
\label{High Order Control Barrier Function Definition}
Let $h:\mathbb{R}^n\to\mathbb{R}$ be $m$-times continuously differentiable. Let $\alpha_1,\ldots,\alpha_m$ be extended class $\mathcal{K}_\infty$ functions, with $\alpha_i$ being $(m-i)$-times continuously differentiable for $i=1,\ldots,m-1$. Fix an open set $\Omega\subseteq\mathcal{X}$ and set $\psi_0:=h$. For $i=1,\ldots,m-1$, require $L_g\psi_{i-1}=\mathbf{0}$ on $\Omega$, so that $\dot{\psi}_{i-1}=L_f\psi_{i-1}$ there. Define
\begin{equation}
\begin{aligned}
\psi_i
&:=L_f\psi_{i-1}+\alpha_i(\psi_{i-1}),
\quad i=1,\ldots,m-1,\\
\psi_m(\mathbf{x},\mathbf{u})
&:=L_f\psi_{m-1}+L_g\psi_{m-1}\mathbf{u}
+\alpha_m(\psi_{m-1}).
\end{aligned}
\end{equation}
Let $\mathcal{C}_i:=\{\mathbf{x}\in\mathbb{R}^n: \psi_{i-1}(\mathbf{x})\geq0\}$ for $i=1,\ldots,m$, and let $\mathcal{I}:=\mathcal{X}\cap\bigcap_{i=1}^{m}\mathcal{C}_i$. The function $h$ is an HOCBF of order $m$ on $\Omega$ if $\mathcal{I}\subseteq\Omega$ and
\begin{equation}
\sup_{\mathbf{u}\in\mathcal{U}}\psi_m(\mathbf{x},\mathbf{u})\geq0,
\qquad
\forall\,\mathbf{x}\in\Omega.
\end{equation}
The admissible control set is $\mathcal{U}_{\mathrm{HOCBF}} (\mathbf{x}):=\{\mathbf{u}\in\mathcal{U}:\psi_m(\mathbf{x},\mathbf{u})\geq0\}$.
\end{definition}

Let $\mathbf{k}(\mathbf{x}):\Omega\to\mathcal{U}$ be a locally Lipschitz feedback law satisfying $\mathbf{k} (\mathbf{x})\in\mathcal{U}_{\mathrm{HOCBF}} (\mathbf{x})$ for all $\mathbf{x}\in\Omega$. Then every closed-loop trajectory starting in $\mathcal{I}$ remains in $\mathcal{I}$ throughout its maximal interval of existence.

For $m=1$, we have $\mathcal{C}_1=\mathcal{C}$ and $\psi_1(\mathbf{x},\mathbf{u})=L_fh(\mathbf{x})+L_gh(\mathbf{x})\mathbf{u}+\alpha_1(h(\mathbf{x}))$, recovering the standard CBF condition~\cite{ames2019control}.

\begin{remark}
If $\psi_m(\mathbf{x},\mathbf{k}(\mathbf{x}))\geq 0$ holds on an open set containing  $\bigcap_{i=1}^{m}\mathcal{C}_i$, successive applications of the Comparison Lemma establish forward invariance of this intersection~\cite{xiao2019control}. This argument does not require $\nabla h\neq 0$ on its boundary as an additional assumption.
\end{remark}

\begin{figure*}[htbp]
    \centering
    \begin{subfigure}[b]{\textwidth}
        \centering
        \includegraphics[width=\linewidth]{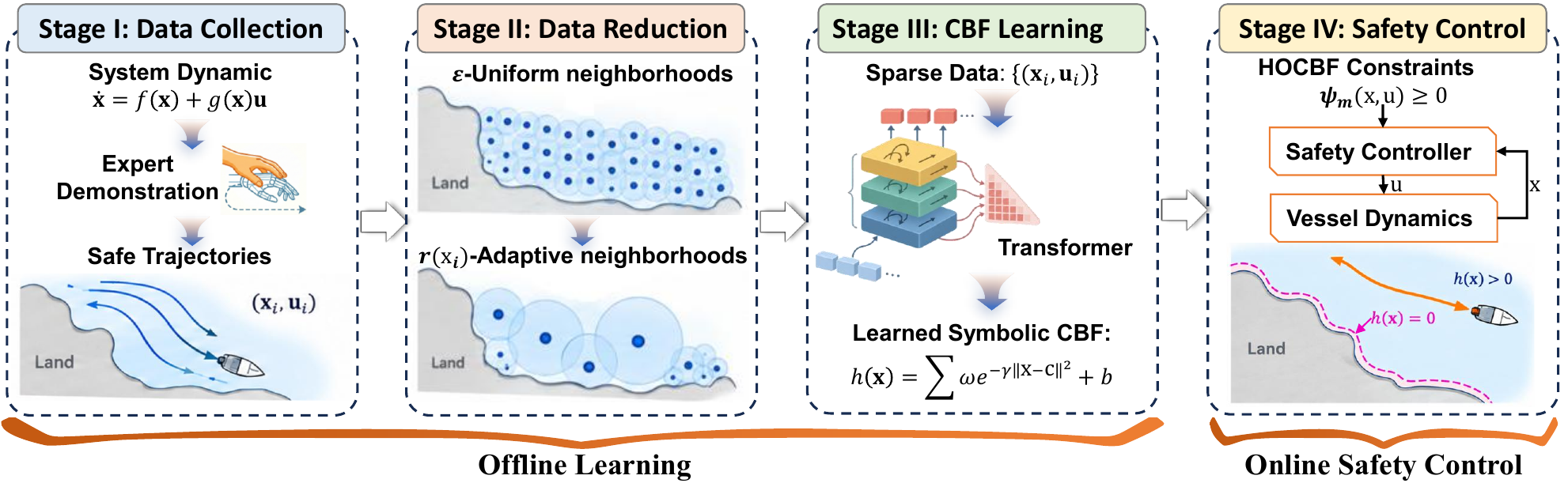}
        \caption{}
        \label{fig:framework_stages}
    \end{subfigure}

    \medskip
    \begin{subfigure}[b]{\textwidth}
        \centering
        \includegraphics[width=\linewidth]{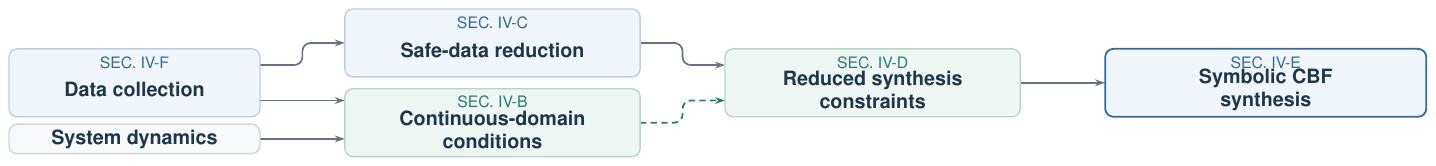}
        \caption{}
        \label{fig:section_iv_roadmap}
    \end{subfigure}
    \caption{Overview of the proposed framework. (a) Four stages: safe data collection, data reduction via neighborhood inflation, Transformer-guided symbolic CBF synthesis, and safety control using the learned CBF. (b) Logical dependencies among Sections IV-B--IV-F; the dashed arrow denotes theoretical support.}
    \label{four stages of the paper}
\end{figure*}

\subsection{Parameterization of RBF }

To synthesize a flexible candidate CBF, we parameterize the function $h(\mathbf{x})$ using an RBF architecture. The foundational element of this network is the Gaussian RBF, given by:
\begin{equation}
    \phi_i(\mathbf{x}) = \exp\left(-\gamma_i \|\mathbf{x} - \mathbf{c}_i\|^2\right),
\end{equation}
where $\mathbf{c}_i \in \mathbb{R}^n$ denotes the center vector of the $i$-th basis function, and $\gamma_i > 0$ governs the spatial decay rate. The global safety certificate $h(\mathbf{x})$ is then constructed as an affine combination of basis functions:
\begin{equation}
    h(\mathbf{x}) = \sum_{i=1}^{K} w_i \phi_i(\mathbf{x}) + b,
    \label{ideal CBF-RBF expression}
\end{equation}
where $K\in\mathbb{N}\setminus\{0\}$ denotes the number of
selected RBF terms, $w_i\in\mathbb{R}$ are the corresponding
coefficients, and $b\in\mathbb{R}$ is the bias term.

We clarify that the selection of Gaussian RBFs to parameterize $h(\mathbf{x})$ is driven by two critical mathematical properties. First, their infinite differentiability ($\mathcal{C}^\infty$) strictly satisfies the $\mathcal{C}^m$ continuity prerequisite for high-order CBF synthesis ($m > 1$), guaranteeing well-defined recursive Lie derivative calculations. Second, unlike global basis functions (e.g., algebraic polynomials or multi-layer perceptrons) that suffer from Runge's phenomenon or global interference, the strictly decaying local activation of RBFs ensures that weight updates primarily affect nearby regions.

To obtain a compact expression for $h$, we use a small number of RBF terms. Since each basis function is concentrated around its center $\mathbf{c}_i$, center placement influences how well $h$ can represent the geometry of the safe set.

\subsection{Problem Formulation}

Expert demonstrations within the true safe set $\mathcal{C}_{\mathrm{true}}$ provide $N_{\text{raw}}\in\mathbb{N}$ safe state--input pairs, with state samples $X_{\text{raw}}:=\{\mathbf{x}_i\}_{i=1}^{N_{\text{raw}}}\subseteq\mathcal{C}_{\mathrm{true}}$ and corresponding inputs $U_{\text{raw}}:=\{\mathbf{u}_i\}_{i=1}^{N_{\text{raw}}}\subseteq\mathcal{U}$. We first extract the peripheral samples of $X_{\text{raw}}$ and conservatively label them as unsafe to form $X_{\mathcal{C}_u}:=\operatorname{bnd} (X_{\text{raw}})=\{\mathbf{x}_j\}_{j=1}^{N_u}$. The remaining state samples and their paired inputs form the intermediate datasets
$
X_{\mathrm{mid}}:=X_{\text{raw}}\setminus X_{\mathcal{C}_u},
U_{\mathrm{mid}}:=\{\mathbf{u}_i\mid \mathbf{x}_i\in X_{\mathrm{mid}}\}.
$
We then remove the peripheral samples of $X_{\mathrm{mid}}$ to obtain the safe state dataset
$
X_{\mathcal{C}_s}
:=X_{\mathrm{mid}}\setminus\operatorname{bnd} (X_{\mathrm{mid}})
=\{\mathbf{x}_i\}_{i=1}^{N_s}.
$
The inputs in $U_{\mathrm{mid}}$ paired with these retained states form $U_{\mathcal{C}_s}:=\{\mathbf{u}_i\}_{i=1}^{N_s}$. Table~\ref{tab:demonstration_datasets} summarizes how the datasets are constructed.

\begin{table}[t]
\centering
\caption{Demonstration Datasets and Their Construction}
\label{tab:demonstration_datasets}
\small
\setlength{\tabcolsep}{4pt}
\begin{tabular}{@{}l p{0.68\columnwidth}@{}}
\toprule
\textbf{Dataset} & \textbf{Construction} \\
\midrule
$(X_{\text{raw}},U_{\text{raw}})$ &
Raw state--input pairs collected through expert demonstrations. \\
\addlinespace
$X_{\mathcal{C}_u}$ &
Peripheral samples $\operatorname{bnd}(X_{\text{raw}})$
conservatively labeled as unsafe. \\
\addlinespace
$(X_{\mathrm{mid}},U_{\mathrm{mid}})$ &
Intermediate samples $X_{\mathrm{mid}}
= X_{\text{raw}}\setminus X_{\mathcal{C}_u}$ and their paired inputs. \\
\addlinespace
$(X_{\mathcal{C}_s},U_{\mathcal{C}_s})$ &
Safe samples $X_{\mathcal{C}_s}
= X_{\mathrm{mid}}\setminus\operatorname{bnd}(X_{\mathrm{mid}})$
and their paired inputs. \\
\bottomrule
\end{tabular}
\end{table}

\begin{problem}
\label{prob:main}
Given the dense safe state--input datasets
$(X_{\mathcal{C}_s},U_{\mathcal{C}_s})$ and the unsafe state dataset
$X_{\mathcal{C}_u}$, we seek to achieve the following two objectives:

\begin{enumerate}
\item Identify a reduced set of representative safe state--input pairs
$(X_{\mathcal{C}_s}^c,U_{\mathcal{C}_s}^c)$ satisfying
\begin{equation}
\begin{aligned}
 X_{\mathcal{C}_s}^c\subseteq X_{\mathcal{C}_s},\ &
|X_{\mathcal{C}_s}^c|\ll |X_{\mathcal{C}_s}|,\\
 \bigcup_{\mathbf{x}_i\in X_{\mathcal{C}_s}^c}
    \mathcal{B}\bigl(\mathbf{x}_i,r(\mathbf{x}_i)\bigr)
     =&
    \bigcup_{\mathbf{x}_i\in X_{\mathcal{C}_s}}
    \mathcal{B}\bigl(\mathbf{x}_i,\varepsilon\bigr)
\end{aligned}
\end{equation}
while preserving the safety-relevant geometric information contained
in the original demonstrations; 

\item Design a compact, continuously differentiable symbolic function
$h:\mathcal{X}\to\mathbb{R}$ parameterized by a finite number of Gaussian
RBF terms:
\begin{equation}
h(\mathbf{x})
=
\sum_{i=1}^{K}
w_i
\exp\left(
-\gamma_i\|\mathbf{x}-\mathbf{c}_i\|^2
\right)
+b,
\end{equation}
\end{enumerate}

The learned function $h(\mathbf{x})$ needs to distinguish the empirical safe and
unsafe regions and satisfy the CBF or HOCBF conditions appropriate
to its relative degree for system~\eqref{system dynamic}, which enables
safety certification over the reconstructed continuous region. 

\end{problem}

\section{Learning Symbolic Expressions for CBFs from Data}

This section presents the proposed framework for synthesizing symbolic CBFs from empirical demonstrations.

\subsection{Framework Overview}

\begin{figure}[htbp]
    \centering

    \begin{subfigure}[b]{0.325\linewidth}
        \centering
        \includegraphics[width=\linewidth]{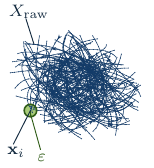}
        \caption{}
    \end{subfigure}\hfill%
    \begin{subfigure}[b]{0.325\linewidth}
        \centering
        \includegraphics[width=\linewidth]{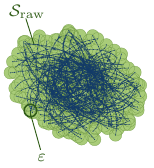}
        \caption{}
    \end{subfigure}\hfill%
    \begin{subfigure}[b]{0.325\linewidth}
        \centering
        \includegraphics[width=\linewidth]{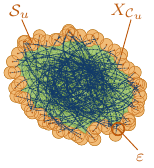}
        \caption{}
    \end{subfigure}

    \caption{Data collection stage. (a) Safe demonstration trajectories and raw sampled states $X_{\text{raw}}$. (b) Initial empirical coverage $\mathcal{S}_{\text{raw}}$ formed by their $\varepsilon$-neighborhoods. (c) Peripheral samples are conservatively relabeled as unsafe to form $X_{\mathcal{C}_u}$, whose $\varepsilon$-neighborhoods form $\mathcal{S}_u$.}
    \label{Dataset construction process}
\end{figure}

In Fig.~\ref{four stages of the paper} (a), we illustrate the proposed four-stage framework using a USV operating in a maritime environment as an example. In this setting, the safety objective is to avoid collisions with land. Stages I--III involve offline learning, while Stage IV implements online safety control. Stage I: Empirical safe state--input demonstrations are collected to form the initial dataset. Stage II: The continuous safe region is approximated by the union of $\varepsilon$-neighborhoods around each sampled state. 

A neighborhood-inflation algorithm then extracts a sparse subset that equivalently represents this region. Stage III: The reduced dataset drives a Transformer-based pipeline to synthesize an explicit, RBF-parameterized symbolic CBF. Stage IV: The CBF or HOCBF constraints associated with the learned function
are incorporated into a safety controller to maintain safe operation under the stated conditions. Fig.~\ref{four stages of the paper} (b) summarizes the logical dependencies among the components presented in this section.

\subsection{From Samples to Continuous-Domain Safety Guarantees}

When an analytical description of the true safe set $\mathcal{C}_{\mathrm{true}}$ is unavailable, we construct empirical coverage regions from expert demonstrations. For $\varepsilon>0$, let $\mathcal{B} (\mathbf{x},\varepsilon):=\{\mathbf{y}\in\mathbb{R}^n\mid\|\mathbf{y}-\mathbf{x}\|\leq\varepsilon\}$ denote the closed Euclidean ball centered at $\mathbf{x}$. For a state sample set $X$, define its empirical coverage region as
$
\mathcal{S} (X):=\bigcup_{\mathbf{x}\in X}\mathcal{B} (\mathbf{x},\varepsilon).
$
We denote the coverage regions of $X_{\text{raw}}$, $X_{\mathrm{mid}}$, $X_{\mathcal{C}_s}$, and $X_{\mathcal{C}_u}$ by $\mathcal{S}_{\text{raw}}$, $\mathcal{S}_{\mathrm{mid}}$, $\mathcal{S}_s$, and $\mathcal{S}_u$, respectively. Fig.~\ref{Dataset construction process} illustrates this construction.

Within the local certification domain $\mathcal{X}$, we seek a compact symbolic CBF $h$ whose learned safe set $\mathcal{C}_s:=\{\mathbf{x}\in\mathcal{X}\mid h(\mathbf{x})\geq0\}$ satisfies $\mathcal{C}_s\subseteq\mathcal{S}_{\text{raw}}\subseteq \mathcal{C}_{\mathrm{true}}$, yielding an inner approximation of the true safe set. We make the following assumption on the empirical safe region.

\begin{assumption}
\label{Dense Coverage and No Internal Voids}
The safe dataset $X_{\mathcal{C}_s}$ is sufficiently dense relative to the chosen neighborhood radius $\varepsilon$ that the empirical safe region $\mathcal{S}_s$ is free of small sampling-induced holes.
\end{assumption}

For each demonstrated input $\mathbf{u}_i\in U_{\mathrm{mid}}$, define $q(\mathbf{x}, \mathbf{u}_i) := \left\langle \nabla h(\mathbf{x}), f(\mathbf{x}) + g(\mathbf{x})\mathbf{u}_i \right\rangle + \alpha(h(\mathbf{x}))$. Assume that $h$ is Lipschitz continuous on $\mathcal{S}_{\mathrm{mid}}\cup\mathcal{S}_u$ with constant $L_h>0$ and that each $q(\cdot,\mathbf{u}_i)$ is Lipschitz continuous on $\mathcal{S}_{\mathrm{mid}}$ with a common constant $L_q>0$. The following lemma uses these bounds to extend the sampled safety and derivative constraints to continuous neighborhoods.

\begin{lemma}[\cite{robey2020learning}]
\label{lemma:lipschitz_extension}
Under the preceding Lipschitz assumptions of $L_h$ and $L_q$, the following statements hold:
\begin{enumerate}
    \item[(i)] If $h(\mathbf{x}_i)\geq L_h\varepsilon$ for all $\mathbf{x}_i\in X_{\mathcal{C}_s}$, then $h(\mathbf{x})\geq0$ for all $\mathbf{x}\in \mathcal{S}_{s}$.

    \item[(ii)] If $q(\mathbf{x}_i,\mathbf{u}_i)\geq L_q\varepsilon$ for each safe state--input pair $(\mathbf{x}_i,\mathbf{u}_i) \in (X_{\mathrm{mid}}, U_{\mathrm{mid}})$. Then, for every \(\mathbf{x}\in\mathcal S_{\mathrm{mid}}\), there exists a demonstrated input \(\mathbf{u}_i\in U_{\mathrm{mid}}\) such that \(q(\mathbf{x},\mathbf{u}_i)\geq0\). 

    \item[(iii)] If $h(\mathbf{x}_j)<-L_h\varepsilon$ for all $\mathbf{x}_j\in X_{\mathcal{C}_u}$, then $h(\mathbf{x})<0$ for all $\mathbf{x}\in\mathcal{S}_u$.
\end{enumerate}
\end{lemma}

Under the coverage conditions, Lemma~\ref{lemma:lipschitz_extension}
yields $\mathcal{S}_s\subseteq\mathcal{C}_s\subseteq\mathcal{S}_{\mathrm{mid}} \subseteq\mathcal{S}_{\text{raw}}\subseteq\mathcal{C}_{\mathrm{true}}$. Thus, $\mathcal{C}_s$ is an inner approximation of the true safe set within the region covered by the demonstrations. The following lemma extends this relative-degree-one result to HOCBFs.

\begin{lemma}[\cite{wang2025data}]
\label{lemma:LearnHighOrderCBF}
Let $h:\mathcal{X}\to\mathbb{R}$ be a candidate HOCBF of order $m$, with associated functions $\psi_0,\ldots,\psi_m$ as defined in Definition~\ref{High Order Control Barrier Function Definition}. Assume that $\psi_0$ is Lipschitz continuous on $\mathcal{S}_{\text{raw}}$ with constant $L_{\psi_0}>0$, and that $\psi_k$, $k\in\{1,\ldots,m-1\}$, is Lipschitz continuous on $\mathcal{S}_s$ with constant $L_{\psi_k}>0$. For each demonstrated safe input $\mathbf{u}_i\in U_{\mathrm{mid}}$, assume that $\psi_m(\cdot,\mathbf{u}_i)$ is Lipschitz continuous on $\mathcal{S}_{\mathrm{mid}}$ with a constant $L_{\psi_m}>0$. Suppose that:
\begin{enumerate}
    \item[(i)] $\psi_0(\mathbf{x}_j)<-L_{\psi_0}\varepsilon$ for all $\mathbf{x}_j \in X_{\mathcal{C}_u}$;

    \item[(ii)] $\psi_k(\mathbf{x}_i)\geq L_{\psi_k}\varepsilon$ for all $\mathbf x_i\in X_{\mathcal C_s}$ and $k\in\{0,\ldots,m-1\}$;

    \item[(iii)] $\psi_m(\mathbf{x}_i,\mathbf{u}_i)\geq L_{\psi_m}\varepsilon$ for each safe state--input pair $(\mathbf{x}_i,\mathbf{u}_i) \in (X_{\mathrm{mid}}, U_{\mathrm{mid}})$.
\end{enumerate}
Then $\psi_0(\mathbf{x})<0$ for all $\mathbf{x}\in\mathcal{S}_u$, and $\psi_k(\mathbf{x})\geq0$ for all $\mathbf{x}\in\mathcal{S}_{s}$ and $k\in\{0,\ldots,m-1\}$. Moreover, $\forall\,\mathbf x\in\mathcal S_{\mathrm{mid}},
\exists\,\mathbf u_i\in U_{\mathrm{mid}}
\text{such that }
\psi_m(\mathbf x,\mathbf u_i)\geq0$. $\mathcal{S}_{s}\subseteq \bigcap_{i=1}^{m}\mathcal{C}_i \subseteq\mathcal{C}_s\subseteq\mathcal{S}_{\mathrm{mid}} \subseteq\mathcal{S}_{\text{raw}}\subseteq\mathcal{C}_{\mathrm{true}}$. Consequently, $h$ is a valid HOCBF on the empirical safe region $\mathcal{C}_s$.
\end{lemma}

The conditions in Lemmas~\ref{lemma:lipschitz_extension} and~\ref{lemma:LearnHighOrderCBF} impose at least one optimization constraint per sampled state. Denser sampling can improve the accuracy of safe set reconstruction while increasing the computational cost of CBF synthesis.

\subsection{Data Reduction via Adaptive Neighborhood Inflation}

\begin{figure}[htbp]
    \centering

    \begin{subfigure}[b]{0.15\textwidth}
        \centering
        \includegraphics[width=\textwidth]{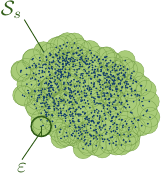}
        \caption{}
    \end{subfigure}
    \hfill
    \begin{subfigure}[b]{0.15\textwidth}
        \centering
        \includegraphics[width=\textwidth]{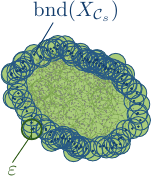}
        \caption{}
    \end{subfigure}
    \hfill
    \begin{subfigure}[b]{0.15\textwidth}
        \centering
        \includegraphics[width=\textwidth]{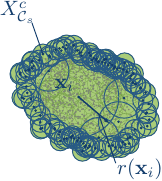}
        \caption{}
    \end{subfigure}

    \caption{Data reduction stage. (a) Empirical safe region $\mathcal{S}_s$ formed by uniform $\varepsilon$-neighborhoods. (b) Extraction of the boundary subset $\operatorname{bnd} (X_{\mathcal{C}_s})$. (c) Reduced safe dataset $X_{\mathcal{C}_s}^c$ and its associated neighborhoods with adaptive radii $r(\mathbf{x}_i)$, obtained through interior sample selection and neighborhood inflation. }
    \label{fig:reduced data safety guarantee}
\end{figure}

To alleviate the computational burden of CBF synthesis without compromising theoretical safety guarantees, we seek to extract a sparse subset of safe samples $X_{\mathcal{C}_s}^c \subset X_{\mathcal{C}_s}$. The objective of this data reduction stage is to minimize the subset cardinality $|X_{\mathcal{C}_s}^c|$ while preserving the original empirical safe region $\mathcal{S}_s$ through adaptive local neighborhoods:
\begin{equation}
    \bigcup_{\mathbf{x}_i \in X_{\mathcal{C}_s}^c} \mathcal{B} (\mathbf{x}_i, r(\mathbf{x}_i)) = \bigcup_{\mathbf{x} \in X_{\mathcal{C}_s}} \mathcal{B} (\mathbf{x}, \varepsilon),
\end{equation}
where $r(\mathbf{x}_i)$ denotes the adaptive radius assigned to each retained sample $\mathbf{x}_i$. Rather than using a uniform neighborhood radius $\varepsilon$ for all safe sampled states, we propose a neighborhood-inflation strategy. The iterative procedure is presented in Algorithm~\ref{alg:greedy_selection} and illustrated in Fig.~\ref{fig:reduced data safety guarantee}.

To preserve the boundary geometry of the empirical safe region $\mathcal{S}_s$, the reduction procedure first retains the boundary samples $\operatorname{bnd}(X_{\mathcal{C}_s})$ obtained from Algorithm~\ref{alg:safe2unsafe}.
For any nonempty set $\mathcal{S}_{\mathrm{ref}}\subseteq\mathbb{R}^n$, define $\operatorname{dist} (\mathbf{x},\mathcal{S}_{\mathrm{ref}}):=\inf_{\mathbf{y}\in\mathcal{S}_{\mathrm{ref}}}\|\mathbf{x}-\mathbf{y}\|$. The following assumption specifies the distance margin required of the retained boundary subset.

\begin{assumption}[Boundary distance margin]
\label{assum:ideal_boundary_thickness}
The retained boundary subset $\operatorname{bnd} (X_{\mathcal{C}_s})$ is a nonempty subset of $X_{\mathcal{C}_s}$. It possesses a sufficient spatial buffer thickness of at least $\varepsilon$. That is, for every $\mathbf{x}\in X_{\mathcal{C}_s}\setminus\operatorname{bnd} (X_{\mathcal{C}_s})$, the following inequality holds:
\begin{equation}
\operatorname{dist}\!\left(\mathbf{x},\operatorname{bnd} (X_{\mathcal{C}_s})\right)+\varepsilon
\leq \operatorname{dist} (\mathbf{x},\partial\mathcal{S}_s).
\end{equation}
\end{assumption}

For the interior states, we employ a farthest-point sampling (FPS) strategy~\cite{gonzalez1985clustering} combined with a discrete radius-inflation rule. At each iteration, the algorithm selects a state $\mathbf{x}_i$ from the unassigned pool $X_{\text{rem}}$ that maximizes the distance to its nearest retained sample, as specified in Line~\ref{line:Farthest Point Sampling} of Algorithm~\ref{alg:greedy_selection}:
\begin{equation}
    \mathbf{x}_i \in \arg\max_{\mathbf{x} \in X_{\text{rem}}} \left( \min_{\mathbf{x}' \in X_{\mathcal{C}_s}^c} \|\mathbf{x} - \mathbf{x}'\| \right).
    \label{eq:fps_metric}
\end{equation}
This max-min criterion favors samples far from those already retained, encouraging a spatially distributed selection of representative states.

Once this $\mathbf{x}_i$ is selected, the algorithm determines the largest integer $k$ such that $\mathcal{B} (\mathbf{x}_i,k\varepsilon)$ contains no previously processed samples, as specified in Line~\ref{line:inflation radius} of Algorithm~\ref{alg:greedy_selection}. It then assigns the radius $r(\mathbf{x}_i)=(k+1)\varepsilon$. The additional $\varepsilon$ ensures that the inflated neighborhood contains the entire original $\varepsilon$-neighborhood of every sample in the core region. The other unassigned samples within this region are therefore removed from $X_{\text{rem}}$, since their neighborhood coverage is represented by the retained sample.

\begin{remark}
The FPS-based neighborhood-inflation strategy is a greedy heuristic that seeks to reduce the number of retained samples while preserving the empirical safe region under the stated geometric assumptions. It does not guarantee a minimum-cardinality subset.
\end{remark}

Algorithm~\ref{alg:greedy_selection} partitions the original safe state dataset into retained and discarded subsets, with the corresponding inputs assigned according to the original state--input pairing:
\begin{equation}
    X_{\mathcal{C}_s} = X_{\mathcal{C}_s}^c \dot\cup X_{\mathcal{C}_s}^{\text{non}}, \quad U_{\mathcal{C}_s} = U_{\mathcal{C}_s}^c \cup U_{\mathcal{C}_s}^{\text{non}}.
\end{equation}
Only the retained state--input pairs are used to impose safe-sample constraints in the subsequent CBF synthesis.

\begin{algorithm}[t]
\caption{Data Reduction via Neighborhood Inflation}
\label{alg:greedy_selection}
\begin{algorithmic}[1]
\State \textbf{Input:} Paired safe state and input datasets $(X_{\mathcal{C}_s},U_{\mathcal{C}_s})$, boundary subset $\operatorname{bnd}(X_{\mathcal{C}_s})$, and neighborhood radius $\varepsilon$.
\State \textbf{Output:} Retained datasets $(X_{\mathcal{C}_s}^c,U_{\mathcal{C}_s}^c)$ with adaptive radii $r(\cdot)$, and discarded datasets $(X_{\mathcal{C}_s}^{\text{non}},U_{\mathcal{C}_s}^{\text{non}})$.

\State Initialize $X_{\mathcal{C}_s}^c\gets\operatorname{bnd} (X_{\mathcal{C}_s})$
       and $U_{\mathcal{C}_s}^c\gets
       \{\mathbf{u}_i\mid 1\leq i\leq N_s,\ \mathbf{x}_i\in X_{\mathcal{C}_s}^c\}$.
       \label{boundary point set}
\State Assign $r(\mathbf{x}_i)\leftarrow\varepsilon$ for all $\mathbf{x}_i\in X_{\mathcal{C}_s}^c$. \label{line:boundary radius}
\State Initialize remaining pool: $X_{\text{rem}}\leftarrow X_{\mathcal{C}_s}\setminus\operatorname{bnd} (X_{\mathcal{C}_s})$.
\State Initialize discarded datasets: $X_{\mathcal{C}_s}^{\text{non}}\leftarrow\emptyset$ and $U_{\mathcal{C}_s}^{\text{non}}\leftarrow\emptyset$.

\State \textbf{Main iteration:}
\While{$X_{\text{rem}}\neq\emptyset$}
    \State Select $\mathbf{x}_i\in\arg\max_{\mathbf{x}\in X_{\text{rem}}}\left(\min_{\mathbf{x}'\in X_{\mathcal{C}_s}^c}\|\mathbf{x}-\mathbf{x}'\|\right)$. \label{line:Farthest Point Sampling}

    \State $k\leftarrow\max\{k\in\mathbb{N}\mid\mathcal{B} (\mathbf{x}_i,k\varepsilon)\cap(X_{\mathcal{C}_s}^c\cup X_{\mathcal{C}_s}^{\text{non}})=\emptyset\}$.\label{line:inflation radius}

    \State Assign the adaptive radius: $r(\mathbf{x}_i)\leftarrow(k+1)\varepsilon$. \label{line:center radius}
    \State $X_{\mathcal{C}_s}^c\leftarrow X_{\mathcal{C}_s}^c\cup\{\mathbf{x}_i\}$, $U_{\mathcal{C}_s}^c\leftarrow U_{\mathcal{C}_s}^c\cup\{\mathbf{u}_i\}$. \label{inner point set}
    \State $X_{\text{rem}}\leftarrow X_{\text{rem}}\setminus\{\mathbf{x}_i\}$.

    \State Identify covered samples: $X_{\text{cov}}\leftarrow X_{\text{rem}}\cap\mathcal{B} (\mathbf{x}_i,k\varepsilon)$.\label{line:k vapepsilon}
    \State $X_{\mathcal{C}_s}^{\text{non}}\leftarrow X_{\mathcal{C}_s}^{\text{non}}\cup X_{\text{cov}}$, $U_{\mathcal{C}_s}^{\text{non}}\leftarrow U_{\mathcal{C}_s}^{\text{non}}\cup\{\mathbf{u}_j\mid\mathbf{x}_j\in X_{\text{cov}}\}$.

    \State $X_{\text{rem}}\leftarrow X_{\text{rem}}\setminus X_{\text{cov}}$.
\EndWhile

\State \Return $X_{\mathcal{C}_s}^c,X_{\mathcal{C}_s}^{\text{non}},U_{\mathcal{C}_s}^c,U_{\mathcal{C}_s}^{\text{non}},r$.
\end{algorithmic}
\end{algorithm}

For the reduced dataset $X_{\mathcal{C}_s}^c$ obtained using Algorithm~\ref{alg:greedy_selection}, define the covered region as $\mathcal{D} := \bigcup_{\mathbf{x}_i \in X_{\mathcal{C}_s}^c} \mathcal{B} (\mathbf{x}_i, r(\mathbf{x}_i))$. The following theorem establishes that the region constructed by Algorithm~\ref{alg:greedy_selection} coincides with the original empirical safe region $\mathcal{S}_s$ under the stated geometric assumptions.

\begin{theorem}
\label{coverage theorem}
Under Assumptions~\ref{Dense Coverage and No Internal Voids} and~\ref{assum:ideal_boundary_thickness}, the region $\mathcal{D}$ constructed by Algorithm~\ref{alg:greedy_selection} satisfies $\mathcal{D}=\mathcal{S}_s$.
\end{theorem}

\begin{proof}
We establish $\mathcal{D}=\mathcal{S}_s$ by proving both inclusions.

\textbf{Case 1: $\mathcal{S}_s \subseteq \mathcal{D}$.} Let $\mathbf{x}$ be an arbitrary state in $\mathcal{S}_s$. By the definition of $\mathcal{S}_s$ and Assumption~\ref{Dense Coverage and No Internal Voids}, there exists $\mathbf{x}_i\in X_{\mathcal{C}_s}$ such that $\|\mathbf{x}-\mathbf{x}_i\|\leq\varepsilon$. We distinguish two scenarios.

\textit{(i):} $\mathbf{x}_i\in X_{\mathcal{C}_s}^c$. Every retained sample is assigned a radius $r(\mathbf{x}_i)\geq\varepsilon$, as specified in Lines~\ref{line:boundary radius} and~\ref{line:center radius} of Algorithm~\ref{alg:greedy_selection}. Therefore, $\|\mathbf{x}-\mathbf{x}_i\|\leq r(\mathbf{x}_i)$, which implies $\mathbf{x}\in\mathcal{B} (\mathbf{x}_i,r(\mathbf{x}_i))\subseteq\mathcal{D}$.

\textit{(ii):} $\mathbf{x}_i\in X_{\mathcal{C}_s}^{\text{non}}$. By Line~\ref{line:k vapepsilon} of Algorithm~\ref{alg:greedy_selection}, the discarded sample $\mathbf{x}_i$ lies within $\mathcal{B} (\mathbf{x}_j,k\varepsilon)$ for some retained sample $\mathbf{x}_j\in X_{\mathcal{C}_s}^c$. Here, $k$ is the expansion factor used when $\mathbf{x}_j$ was retained, and $r(\mathbf{x}_j)=(k+1)\varepsilon$. The triangle inequality gives

\begin{equation}
\begin{aligned}
\|\mathbf{x}-\mathbf{x}_j\| & \le \|\mathbf{x}-\mathbf{x}_i\|+\|\mathbf{x}_i-\mathbf{x}_j\| \\
& \le \varepsilon + k\varepsilon = (k+1)\varepsilon = r(\mathbf{x}_j).
\end{aligned}
\end{equation}
Thus, $\mathbf{x}\in \mathcal{B} (\mathbf{x}_j,r(\mathbf{x}_j)) \subseteq \mathcal{D}$. Both cases imply $\mathbf{x}\in\mathcal{D}$. Since $\mathbf{x}\in\mathcal{S}_s$ was arbitrary, we conclude that $\mathcal{S}_s\subseteq\mathcal{D}$.

\textbf{Case 2: $\mathcal{D} \subseteq \mathcal{S}_s$.} For any arbitrary state $\mathbf{x} \in \mathcal{D}$, the construction of $\mathcal{D}$ ensures the existence of a retained sample $\mathbf{x}_i \in X_{\mathcal{C}_s}^c$ such that $\mathbf{x} \in \mathcal{B} (\mathbf{x}_i, r(\mathbf{x}_i))$. Following Lines~\ref{boundary point set} and \ref{inner point set} in Algorithm~\ref{alg:greedy_selection}, $X_{\mathcal{C}_s}^c$ is partitioned into boundary states $\operatorname{bnd} (X_{\mathcal{C}_s})$ and interior states $X_{\mathcal{C}_s}^c \setminus \operatorname{bnd} (X_{\mathcal{C}_s})$. Thus, we consider two scenarios for $\mathbf{x}_i$:

\textit{(i):} $\mathbf{x}_i\in\operatorname{bnd} (X_{\mathcal{C}_s})$. By Lines~\ref{boundary point set} and \ref{line:boundary radius} of Algorithm~\ref{alg:greedy_selection}, retained boundary samples are assigned the radius $r(\mathbf{x}_i)=\varepsilon$. Since $\mathbf{x}_i\in X_{\mathcal{C}_s}$, the definition of $\mathcal{S}_s$ gives $\mathcal{B} (\mathbf{x}_i,\varepsilon)\subseteq\mathcal{S}_s$. Hence, $\mathbf{x}\in\mathcal{S}_s$.

\textit{(ii):} $\mathbf{x}_i\in X_{\mathcal{C}_s}^c\setminus\operatorname{bnd} (X_{\mathcal{C}_s})$. When $\mathbf{x}_i$ is selected, all samples in $\operatorname{bnd} (X_{\mathcal{C}_s})$ are already retained. The closed-ball exclusion condition in Line~\ref{line:inflation radius} of Algorithm~\ref{alg:greedy_selection} therefore implies $k\varepsilon<\operatorname{dist} (\mathbf{x}_i,\operatorname{bnd} (X_{\mathcal{C}_s}))$. Combining the radius assignment in Line~\ref{line:center radius} with Assumption~\ref{assum:ideal_boundary_thickness} gives
\begin{equation}
\begin{aligned}
r(\mathbf{x}_i)
&=(k+1)\varepsilon\\
&<\operatorname{dist}\!\left(\mathbf{x}_i,\operatorname{bnd} (X_{\mathcal{C}_s})\right)+\varepsilon\\
&\leq\operatorname{dist} (\mathbf{x}_i,\partial\mathcal{S}_s).
\end{aligned}
\end{equation}
This bound ensures that $\mathcal{B} (\mathbf{x}_i,r(\mathbf{x}_i))\subseteq\mathcal{S}_s$. Hence, $\mathbf{x}\in\mathcal{S}_s$. Both cases imply $\mathbf{x}\in\mathcal{S}_s$, so $\mathcal{D}\subseteq\mathcal{S}_s$. Combining the two inclusions yields $\mathcal{S}_s=\mathcal{D}$.
\end{proof}

\subsection{CBF Synthesis from Reduced Datasets}
\label{CBF Synthesis from Reduced Datasets}

In the previous subsection, Theorem~\ref{coverage theorem} establishes that the adaptive neighborhoods $\mathcal{B} (\mathbf{x}_i,r(\mathbf{x}_i))$ associated with $X_{\mathcal{C}_s}^c$ preserve the empirical safe region. The following theorem extends the HOCBF conditions imposed on the retained state--input pairs $(X_{\mathcal{C}_s}^c,U_{\mathcal{C}_s}^c)$. Define the state-input pairs for the retained safe samples and the buffer region as
$
\mathcal{P}_c := \{(\mathbf{x}_i,\mathbf{u}_i)\mid \mathbf{x}_i\in X_{\mathcal{C}_s}^c\},
\mathcal{P}_{\mathrm{buf}} := \{(\mathbf{x}_i,\mathbf{u}_i)\mid \mathbf{x}_i\in X_{\mathrm{mid}}\setminus X_{\mathcal{C}_s}\}
$.

\begin{theorem}
\label{sparse set safety on HOCBF}
Let $h$ be a candidate HOCBF of order $m$, with $\psi_0,\ldots,\psi_m$ as in Definition~\ref{High Order Control Barrier Function Definition}. Assume the coverage in Theorem~\ref{coverage theorem} and $\mathcal{C}_s\subseteq\operatorname{Int}(\mathcal{X}\cap\mathcal{S}_{\mathrm{raw}})$. Let $L_{\psi_0}>0$ and $L_{\psi_k}>0$ be Lipschitz constants for $\psi_0$ on $\mathcal{S}_{\text{raw}}$ and $\psi_k$ on $\mathcal{S}_s$ for $1\leq k<m$, respectively. Let $L_{\psi_m}>0$ be a common Lipschitz constant on $\mathcal{S}_{\mathrm{mid}}$ for $\psi_m(\cdot,\mathbf{u}_i)$ over all $(\mathbf{x}_i,\mathbf{u}_i)\in\mathcal{P}_c\cup\mathcal{P}_{\mathrm{buf}}$. Suppose the following inequalities hold.
\begin{equation}
\begin{aligned}
\psi_k(\mathbf{x}_i)
&\geq L_{\psi_k}r(\mathbf{x}_i),\ \forall \mathbf{x}_i\in X_{\mathcal{C}_s}^c,\ k\in\{0,\ldots,m-1\},\\
\psi_m(\mathbf{x}_i,\mathbf{u}_i)
&\geq L_{\psi_m}r(\mathbf{x}_i),\forall\,(\mathbf{x}_i,\mathbf{u}_i)\in\mathcal{P}_c,\\
\psi_m(\mathbf{x}_i,\mathbf{u}_i)
&\geq L_{\psi_m}\varepsilon,\forall\,(\mathbf{x}_i,\mathbf{u}_i)\in\mathcal{P}_{\mathrm{buf}},\\
\psi_0(\mathbf{x}_j)
&<-L_{\psi_0}\varepsilon,\forall\,\mathbf{x}_j\in X_{\mathcal{C}_u}.
\end{aligned}
\end{equation}
Then $\Omega:=\operatorname{Int}(\mathcal{X}\cap\mathcal{S}_{\mathrm{raw}})
\setminus\mathcal{S}_u$ is open, $\mathcal{I}:=\mathcal{X}\cap\bigcap_{i=1}^{m}\mathcal{C}_i$ and $\mathcal{X}\cap\mathcal{S}_s\subseteq\mathcal{I}\subseteq\mathcal{C}_s
\subseteq\Omega\subseteq\mathcal{X}\cap\mathcal{S}_{\mathrm{mid}}$. For every $\mathbf{x}\in\Omega$, there exists $\mathbf{u}\in\mathcal{U}$ such that $\psi_m(\mathbf{x},\mathbf{u})\geq0$. Thus, $h$ is an HOCBF of order $m$ on $\Omega$.

\end{theorem}

\begin{proof}
Let $\mathbf{x}\in\mathcal{S}_s$ be an arbitrary state. Since the adaptive neighborhoods cover $\mathcal{S}_s$, by Theorem~\ref{coverage theorem} there is a retained sample $\mathbf{x}_i\in X_{\mathcal{C}_s}^c$ such that $\|\mathbf{x}-\mathbf{x}_i\|\leq r(\mathbf{x}_i)$. For each $k\in\{0,\ldots,m-1\}$, Lipschitz continuity and the assumed sampled constraint
$\psi_k(\mathbf{x}_i)\geq L_{\psi_k}r(\mathbf{x}_i)$ give
\begin{equation}
\begin{aligned} 
\psi_k(\mathbf{x}) &= \psi_k(\mathbf{x}_i) + \psi_k(\mathbf{x}) - \psi_k(\mathbf{x}_i)  \\ 
& \geq \psi_k(\mathbf{x}_i) - |\psi_k(\mathbf{x}) - \psi_k(\mathbf{x}_i)| \\
& \geq \psi_k(\mathbf{x}_i) - L_{\psi_k} \| \mathbf{x} - \mathbf{x}_i \| \\
& \geq L_{\psi_k} r(\mathbf{x}_i) - L_{\psi_k} r(\mathbf{x}_i) = 0.
\end{aligned} 
\label{eq:reduced_psi_k_bound}
\end{equation}
With the demonstrated input $\mathbf{u}_i$ paired with $\mathbf{x}_i$ held fixed, the same argument gives
\begin{equation}
\begin{aligned}
\psi_m(\mathbf{x},\mathbf{u}_i)
&\geq \psi_m(\mathbf{x}_i,\mathbf{u}_i)
      -L_{\psi_m}\|\mathbf{x}-\mathbf{x}_i\|\\
&\geq L_{\psi_m}\bigl(r(\mathbf{x}_i)-\|\mathbf{x}-\mathbf{x}_i\|\bigr)
\geq 0.
\end{aligned}
\label{eq:reduced_psi_m_bound}
\end{equation}

For any $\mathbf{x}\in\mathcal{S}_{\mathrm{mid}}\setminus\mathcal{S}_s$, there is a buffer sample $\mathbf{x}_i\in X_{\mathrm{mid}}\setminus X_{\mathcal{C}_s}$ such that $\|\mathbf{x}-\mathbf{x}_i\|\leq\varepsilon$. Applying the Lipschitz bound to its paired input $\mathbf{u}_i$ yields
\begin{equation}
\psi_m(\mathbf{x},\mathbf{u}_i)
\geq L_{\psi_m}\bigl(\varepsilon-\|\mathbf{x}-\mathbf{x}_i\|\bigr)
\geq 0.
\end{equation}
Thus, the highest-order constraint is pointwise feasible throughout $\mathcal{S}_{\mathrm{mid}}$.

For any $\mathbf{x}\in\mathcal{S}_u$, choose $\mathbf{x}_j\in X_{\mathcal{C}_u}$ with $\|\mathbf{x}-\mathbf{x}_j\|\leq\varepsilon$. Then
\begin{equation}
\psi_0(\mathbf{x})
\leq \psi_0(\mathbf{x}_j)+L_{\psi_0}\|\mathbf{x}-\mathbf{x}_j\|
<0.
\end{equation}

Hence, $\mathcal{C}_s\cap\mathcal{S}_u=\varnothing$. The coverage assumption and this disjointness give $\mathcal{C}_s\subseteq\Omega$. By~\eqref{eq:reduced_psi_k_bound}, $\psi_0=h$, and $\mathcal{S}_{\mathrm{raw}}=\mathcal{S}_{\mathrm{mid}}\cup\mathcal{S}_u$, we obtain $\mathcal{X}\cap\mathcal{S}_s\subseteq\mathcal{I}\subseteq\mathcal{C}_s \subseteq\Omega\subseteq\mathcal{X}\cap\mathcal{S}_{\mathrm{mid}}$. For every $\mathbf{x}\in\Omega$, pointwise feasibility on $\mathcal{S}_{\mathrm{mid}}$ ensures that there exists $\mathbf{u}\in\mathcal{U}$ such that $\psi_m(\mathbf{x},\mathbf{u})\geq0$. By Definition~\ref{High Order Control Barrier Function Definition}, $h$ is an HOCBF of order $m$ on $\Omega$.
\end{proof}

Using the sampled constraints in Theorem~\ref{sparse set safety on HOCBF}, we formulate the search for $h\in\mathcal{H}$ using the data $\mathcal{P}_c, \mathcal{P}_{\mathrm{buf}}$ and the unsafe states $X_{\mathcal{C}_u}$ as the following feasibility problem, where $\mathcal{H}$ denotes the candidate RBF family in~\eqref{ideal CBF-RBF expression}:

\begin{equation}
\begin{aligned}
\text{Find}\quad & h\in\mathcal{H}\\
\text{s.t.}\quad
& \psi_k(\mathbf{x}_i)\geq L_{\psi_k}r(\mathbf{x}_i), \forall\,\mathbf{x}_i\in X_{\mathcal{C}_s}^c,
  k=0,\ldots,m-1,\\
& \psi_m(\mathbf{x}_i,\mathbf{u}_i)\geq L_{\psi_m}r(\mathbf{x}_i),\forall\,(\mathbf{x}_i,\mathbf{u}_i)\in\mathcal{P}_c,\\
& \psi_m(\mathbf{x}_i,\mathbf{u}_i)\geq L_{\psi_m}\varepsilon,\forall\,(\mathbf{x}_i,\mathbf{u}_i)\in\mathcal{P}_{\mathrm{buf}},\\
& \psi_0(\mathbf{x}_j)<-L_{\psi_0}\varepsilon,\forall\,\mathbf{x}_j\in X_{\mathcal{C}_u}.
\end{aligned}
\label{hocbf optimization}
\end{equation}

The feasibility formulation in~\eqref{hocbf optimization} also applies to constraints of relative degree one. For $m=1$ and $\alpha_1=\alpha$, we have $\psi_0=h$ and $\psi_1=q$. Accordingly, the safe-sample constraints in~\eqref{hocbf optimization} become $h(\mathbf{x}_i)\geq L_{\psi_0}r(\mathbf{x}_i)$ and $q(\mathbf{x}_i,\mathbf{u}_i)\geq L_{\psi_1}r(\mathbf{x}_i)$ for every $\mathbf{x}_i\in X_{\mathcal{C}_s}^c$ and its corresponding demonstrated input $\mathbf{u}_i$. This reduces to the first-order case, where the HOCBF reduces to a standard CBF. 

The next subsection describes how the sampled constraints in~\eqref{hocbf optimization} guide the Transformer-based search for a compact symbolic CBF $h(\mathbf{x})$ in the RBF form~\eqref{ideal CBF-RBF expression}.

\begin{figure*}[!htbp]
\begin{center}
\includegraphics[width=0.98\textwidth]{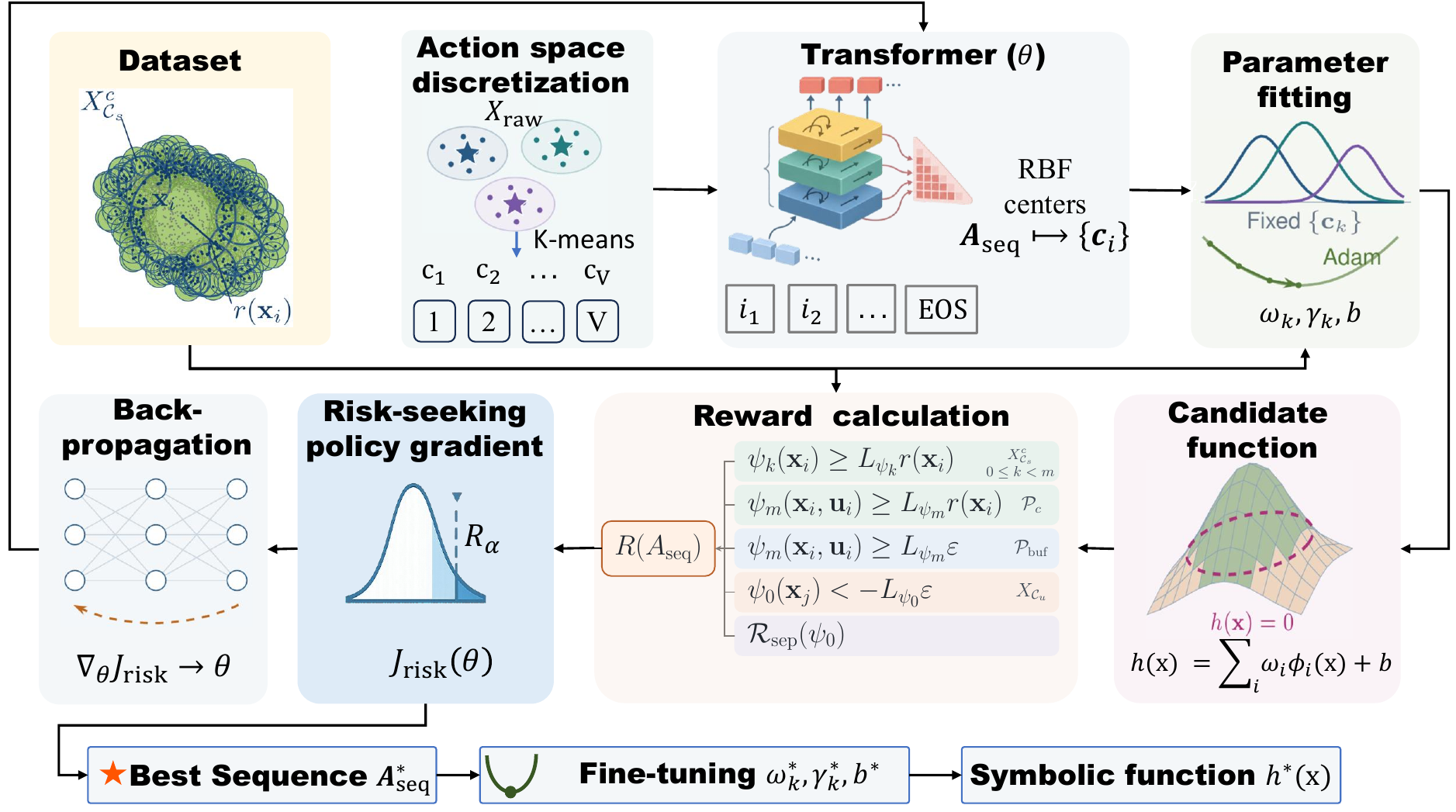}
\caption{CBF learning stage. Overview of the reinforcement learning-based pipeline for symbolic CBF synthesis. Initial datasets undergo action space discretization via k-means clustering to extract candidate centers $\{\mathbf{c}_1, ..., \mathbf{c}_V\}$. The Transformer network, parameterized by $\theta$, learns to select the critical RBF centers $\{\mathbf{c}_i\}$. These centers are combined with optimized coefficients to construct the candidate function $\psi_0$. The reward $R(A_{\mathrm{seq}})$ guides the Transformer updates through a risk-seeking policy gradient. After training, the continuous parameters for the highest-reward sequence $A_{\mathrm{seq}}^*$ are fine-tuned to obtain the final symbolic CBF $h^*(\mathbf{x})$.}
\label{overall structure}
\end{center}
\end{figure*}

\subsection{Symbolic CBF Synthesis Using a Transformer}
\label{sec:symbolic_cbf_synthesis}

The selected RBF centers define the structure of the candidate CBF. To obtain a compact expression, we seek a small set of RBF centers for which the fitted CBF satisfies the sampled constraints. Since the contribution of each center depends on the other selected terms and their parameters, we adopt an autoregressive Transformer whose self-attention mechanism conditions each choice on the previously selected indices~\cite{vaswani2017attention}. With the selected centers fixed, gradient-based optimization adjusts $(w_i,\gamma_i,b)$ to satisfy the sampled constraints. The resulting objective value measures constraint satisfaction and provides reward feedback to update the Transformer's selection policy.

The synthesis procedure consists of the following five phases, as illustrated in Fig.~\ref{overall structure}.

\subsubsection{Phase I: Candidate Dictionary and Decoder-Only Architecture}

We apply k-means clustering~\cite{lloyd1982least} to $X_{\text{raw}}$ to obtain $V\in\mathbb{Z}_{>0}$ centroids forming the candidate dictionary $\mathcal{C}_{\mathrm{RBF}}=\{\mathbf{c}_1,\ldots, \mathbf{c}_v,\ldots, \mathbf{c}_V\}\subset\mathbb{R}^n$. Let $\mathcal{V}:=\{1,\ldots, v,\ldots, V\}$ denote the index set, and define $\mathcal{M}:\mathcal{V}\to\mathcal{C}_{\mathrm{RBF}}$ by $\mathcal{M} (v)=\mathbf{c}_v$. The decoder-only Transformer is trained for a fixed scenario and requires retraining for new scenarios. Dictionary construction and architecture details are provided in Sections~\ref{app:candidate_dictionary} and \ref{app:decoder_architecture} of the Appendix.

\subsubsection{Phase II: Autoregressive Sampling and Exploration}

The Transformer autoregressively generates sequences $A_{\mathrm{seq}}=[i_1,\ldots, i_k, \ldots, i_K,\mathrm{EOS}]$, where $i_k\in\mathcal{V}$ and $\mathrm{EOS}$ marks the end of the sequence. We sample $N_{\text{seq}}\in\mathbb{Z}_{>0}$ sequences in parallel.

\subsubsection{Phase III: Continuous Parameter Optimization}

Mapping $A_{\mathrm{seq}}$ through $\mathcal{M}$ fixes the selected centers $\mathbf{c}_{i_k}=\mathcal{M} (i_k)$, $k=1,\ldots,K$. A batched Adam optimizer updates $(w_k,\gamma_k,b)$ using $(X_{\mathcal{C}_s}^c,U_{\mathcal{C}_s}^c)$ and $X_{\mathcal{C}_u}$ by optimizing the following objective, which measures how well the candidate CBF satisfies the constraints in~\eqref{hocbf optimization}:

\begin{small}
\begin{equation}
\begin{aligned}
\mathcal{L}_{\text{CBF}} (h)
={}&\sum_{k=0}^{m-1}
\sum_{\mathbf{x}_i\in X_{\mathcal{C}_s}^c}
\lambda_k
\bigl[\psi_k(\mathbf{x}_i)-L_{\psi_k}r(\mathbf{x}_i)\bigr]^-\\
&+\lambda_m\sum_{(\mathbf{x}_i,\mathbf{u}_i)\in\mathcal{P}_c}
\bigl[\psi_m(\mathbf{x}_i,\mathbf{u}_i)-L_{\psi_m}r(\mathbf{x}_i)\bigr]^-\\
&+\lambda_m\sum_{(\mathbf{x}_i,\mathbf{u}_i)\in\mathcal{P}_{\mathrm{buf}}}
\bigl[\psi_m(\mathbf{x}_i,\mathbf{u}_i)-L_{\psi_m}\varepsilon\bigr]^-\\
&+\lambda_{m+1}\sum_{\mathbf{x}_j\in X_{\mathcal{C}_u}}
\bigl[\psi_0(\mathbf{x}_j)+L_{\psi_0}\varepsilon\bigr]^+\\
&+\lambda_{m+2}\mathcal{R}_{\text{sep}} (\psi_0).
\end{aligned}
\label{eq:physics_reward}
\end{equation}
\end{small}

where $\lambda_0,\ldots,\lambda_{m+2}>0$ are penalty coefficients. The term $\mathcal{R}_{\text{sep}}$ helps prevent the candidate CBF from collapsing to a constant function and is defined in Section~\ref{app:separation_regularization} of the Appendix. For each sequence $A_{\mathrm{seq}}$, the Transformer receives the reward $R(A_{\mathrm{seq}})=-\mathcal{L}_{\text{CBF}}^*(A_{\mathrm{seq}})$, where $\mathcal{L}_{\text{CBF}}^*(A_{\mathrm{seq}})$ denotes the loss obtained after optimizing the continuous parameters for that sequence.

\subsubsection{Phase IV: Risk-Seeking Policy Updates}

We update the Transformer using risk-seeking policy gradients~\cite{petersen2019deep}, focusing on high-reward RBF-center sequences. Let $\theta$ denote the trainable parameters of the Transformer, $\pi_\theta$ its distribution over center-index sequences, and $0<\alpha<1$ the target elite fraction. For a batch of $N_{\text{seq}}$ sequences $A_{\mathrm{seq},i}$ sampled from $\pi_\theta$, let $\widehat{R}_\alpha(\theta)$ denote the empirical $(1-\alpha)$-quantile of the rewards and $N_{\text{elite}}$ the number of sequences satisfying $R(A_{\mathrm{seq},i})\geq\widehat{R}_\alpha(\theta)$. The gradient of the risk-seeking objective $J_{\text{risk}} (\theta;\alpha)$, defined in Section~\ref{app:risk_seeking_updates} of the Appendix, is estimated as
\begin{equation}
\begin{aligned}
\nabla_\theta J_{\text{risk}} (\theta;\alpha)
&\approx
\frac{1}{N_{\text{elite}}}
\sum_{i=1}^{N_{\text{seq}}}
\big[R(A_{\mathrm{seq},i})-\widehat{R}_\alpha(\theta)\big]\\
&\quad \cdot
\mathbf{1}_{\{R(A_{\mathrm{seq},i})\geq\widehat{R}_\alpha(\theta)\}}
\nabla_\theta\log\pi_\theta(A_{\mathrm{seq},i}),
\end{aligned}
\label{eq:risk_gradient_estimator}
\end{equation}
where $\mathbf{1}_{\{\cdot\}}$ equals one when its condition holds and zero otherwise. The log-probability gradients are computed by backpropagation, and the estimate in~\eqref{eq:risk_gradient_estimator} is used to update $\theta$ by gradient ascent. Phases II--IV are repeated during training.

\subsubsection{Phase V: Post-Training Parameter Fine-Tuning}

Because continuous parameter optimization during training uses a limited number of gradient steps, we further refine the candidate with the highest reward after training. With its sequence $A_{\mathrm{seq}}^*$ and corresponding RBF centers $\mathbf{c}_k^*$ fixed, we perform additional gradient updates on $(w_k,\gamma_k,b)$ to obtain the final expression $h^*(\mathbf{x})$. The fine-tuning objective and implementation details are provided in Section~\ref{app:post_training_refinement} of the Appendix.

The training framework searches for symbolic expressions with progressively improved constraint satisfaction, although convergence to a fully feasible solution is not theoretically guaranteed. If the final reward confirms satisfaction of all sampled constraints in~\eqref{hocbf optimization}, the resulting expression $h^*(\mathbf{x})$ satisfies the corresponding continuous-domain CBF conditions under the stated assumptions.

\subsection{Data Collection}
\label{Data Collection}

The raw demonstration datasets $X_{\text{raw}}$ and $U_{\text{raw}}$ are constructed by collecting state--input pairs $(\mathbf{x}_i,\mathbf{u}_i)$ either through manual expert demonstrations or by extracting safe trajectory segments from baseline planning and control methods (e.g., trajectory planning~\cite{karaman2011sampling} or artificial potential field (APF) methods~\cite{khatib1986real, kozlov2025artificial}). These baseline methods do not need to provide formal safety guarantees. To support reliable learning, the collected data should provide dense geometric coverage of the operational safe region.

Algorithm~\ref{alg:safe2unsafe} (see Section~\ref{app:data_collection} of the Appendix), constructs the conservatively labeled unsafe state dataset $X_{\mathcal{C}_u}$, the intermediate state--input datasets $(X_{\mathrm{mid}},U_{\mathrm{mid}})$, and the safe state--input datasets $(X_{\mathcal{C}_s},U_{\mathcal{C}_s})$. It also extracts and returns the boundary subset $\operatorname{bnd}(X_{\mathcal{C}_s})$.

\begin{table*}[t] %
\centering
\caption{Comparison of the Symbolic CBF Method with Baseline Methods}
\label{tab:cbf_comparison}
\begin{tabular}{@{}l p{3.4cm} p{2.6cm} p{3.5cm} p{4.0cm}@{}}
\toprule
\textbf{Method} & \textbf{Parameter Scale} & \textbf{Mathematical Structure} & \textbf{Geometric Conservatism} & \textbf{Embedded Deployability} \\ 
\midrule
APF \cite{khatib1986real} & 2 weights & Explicit Analytical & High (Bounding volumes) & High (Hardware-agnostic) \\ 
\addlinespace %
DNN-CBF \cite{robey2020learning} & $>10^4$ weights & Black-box Nonlinear & Low (Data-driven fitting) & Low (Requires DNN libraries) \\ 
\addlinespace
RFF-CBF \cite{robey2020learning} & $1024$ weights & Explicit Analytical & Low (Data-driven fitting) & Medium (Heavy matrix ops) \\ 
\addlinespace
\rowcolor{gray!15} Symbolic CBF (Ours) & 20--50 weights & Explicit Analytical & Low (Data-driven fitting) & High (Zero-dependency) \\ 
\bottomrule
\end{tabular}
\end{table*}

\section{Algorithm Evaluation}

In this section, we present the simulation and experimental results to validate the efficacy of the proposed framework. The core generative model features an 8-layer decoder-only Transformer architecture equipped with 8 attention heads per layer. All training and validation runs were conducted on an NVIDIA V100 GPU. To thoroughly assess the algorithm's capability, we evaluate its performance across different systems with relative degrees one and two.

\subsection{Baseline Methods}
To evaluate the efficacy of our proposed approach, we benchmark it against two established learning-based function approximators: deep neural networks (DNN) and random Fourier features (RFF) \cite{robey2020learning}. Additionally, the classic APF method~\cite{khatib1986real} is employed as a traditional, non-learning-based baseline.

(i) For the \textbf{DNN-CBF}~\cite{robey2020learning}, we use a multilayer perceptron with two 128-neuron hidden layers and $\tanh$ activation functions. The resulting parameterization is
\begin{equation}
h_{\text{DNN}} (\mathbf{x}):  W_3 \tanh \left( W_2 \tanh \left( W_1 \mathbf{x} + b_1 \right) + b_2 \right) + b_3,
\end{equation}
where $\mathbf{x}\in\mathbb{R}^n$ is the system state, $W_1\in\mathbb{R}^{128\times n}$, $W_2\in\mathbb{R}^{128\times128}$, and $W_3\in\mathbb{R}^{1\times128}$ are the weight matrices, and $b_1,b_2\in\mathbb{R}^{128}$ and $b_3\in\mathbb{R}$ are the biases. While DNNs possess the universal approximation capability to represent safe sets with complex geometry, their deeply nested, nonlinear structures inherently lack interpretability. The absence of a concise, explicit mathematical expression makes rigorous downstream control synthesis and formal verification difficult.

(ii) The \textbf{RFF-CBF} baseline~\cite{robey2020learning} approximates a CBF with a finite sum of cosine basis functions,
\begin{equation}
h_{\text{RFF}} (\mathbf{x}) = \sqrt{\frac{2}{D}} \sum_{i=1}^{D} W_i \cos \left( \omega_i^T \mathbf{x} + b_i \right) + w_0,
\end{equation}
where $D=1024$ is the number of basis functions. The frequency vectors $\omega_i\sim\mathcal{N}(0,\sigma^{-2}I)$ and phase shifts $b_i\sim\mathcal{U}(0,2\pi)$ are sampled before training and held fixed. Here, $\sigma>0$ is the kernel length scale and $I$ is the identity matrix. Only the weights $W_i$ and bias $w_0$ are learned. Although the RFF baseline provides an explicit mathematical expression, its use of a large, fixed collection of basis functions can be viewed as a brute-force fitting strategy. Increasing the basis dimension may improve approximation accuracy, but also increases the computational burden of CBF evaluation.

(iii) The \textbf{APF method}~\cite{khatib1986real} serves as a traditional analytical baseline. It guides motion along the negative gradient of the total potential
\begin{equation}
U_{\text{total}} (\mathbf{x}) = U_{\text{att}} (\mathbf{x}) + U_{\text{rep}} (\mathbf{x}),
\end{equation}
where $U_{\text{att}}$ and $U_{\text{rep}}$ are the attractive and repulsive potentials, respectively. Let $d(\mathbf{x})$ denote the distance to the obstacle boundary and $d_0>0$ the influence distance. The repulsive potential is proportional to $\left(1/d(\mathbf{x})-1/d_0\right)^2$ for $0<d(\mathbf{x})<d_0$ and vanishes for $d(\mathbf{x})\geq d_0$. To simplify distance calculations for complex obstacles, the APF baseline uses conservative bounding volumes, such as circles or ellipsoids. These rough geometric approximations reduce the available safe workspace.

\begin{figure}[!htbp]
\begin{center}
\includegraphics[width=0.48\textwidth]{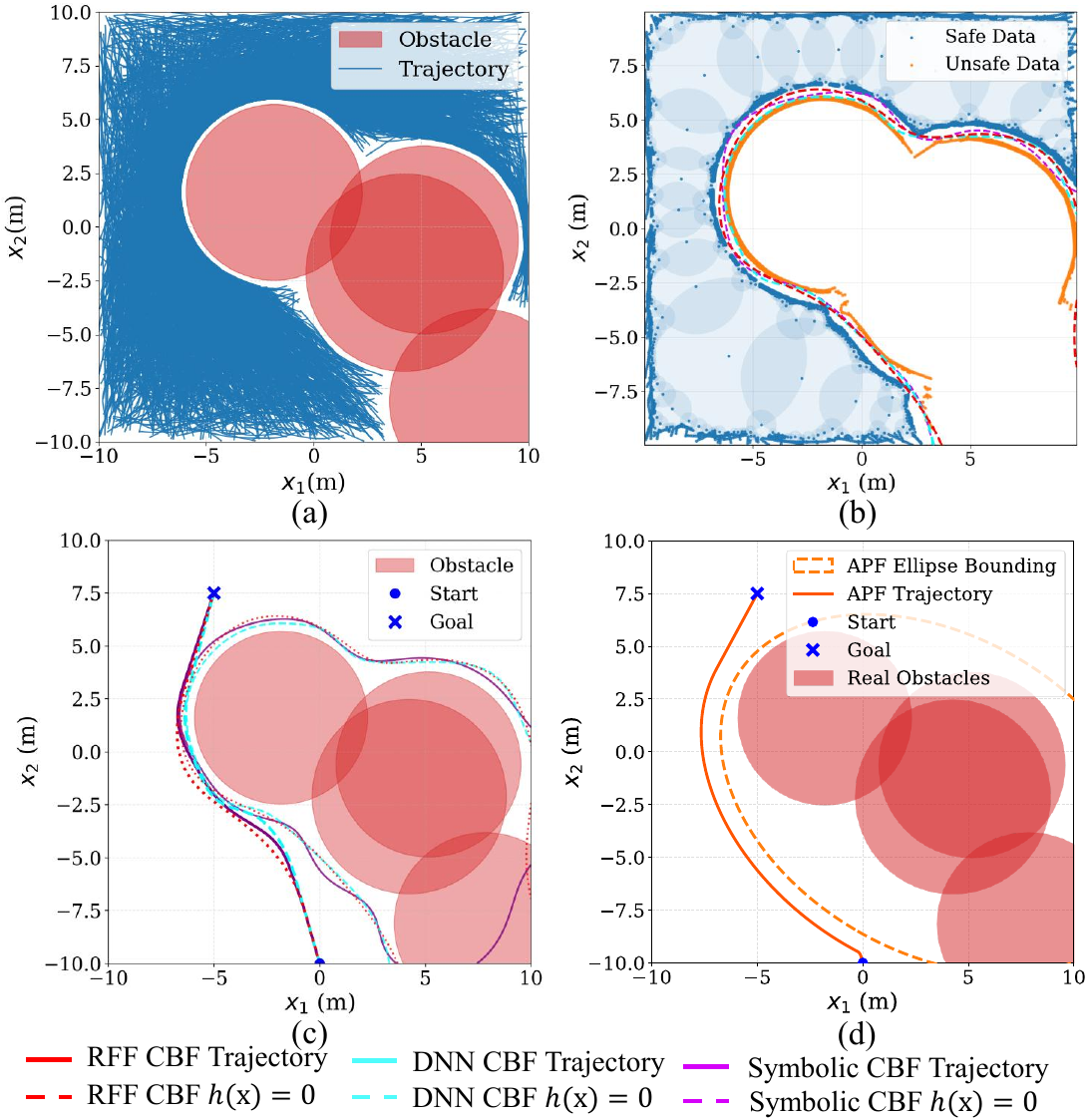}    
\caption{Simulation 1 results: (a) The original empirical safe dataset collected via trajectory planning. (b) Data reduction using Algorithm~\ref{alg:greedy_selection} and the resulting zero-level set $h(\mathbf{x})=0$ of the learned CBF. (c)--(d) Closed-loop trajectories generated by the learned CBF controller and the APF baseline, respectively.}
\label{auv simulation}
\end{center}
\end{figure}

Table~\ref{tab:cbf_comparison} summarizes the comparison with the baseline methods. The proposed symbolic CBF captures the complex geometry of empirical safe regions using a compact RBF expression that can be evaluated with standard mathematical routines. Its compact representation can reduce memory requirements and online evaluation costs relative to the tested DNN-CBF \cite{robey2020learning} and RFF-CBF \cite{robey2020learning} implementations, facilitating deployment on embedded hardware. In the evaluated scenarios, the symbolic CBF controller makes better use of the navigable workspace and yields shorter collision-free paths than the APF baseline.

\begin{figure}[!htbp]
\begin{center}
\includegraphics[width=0.48\textwidth]{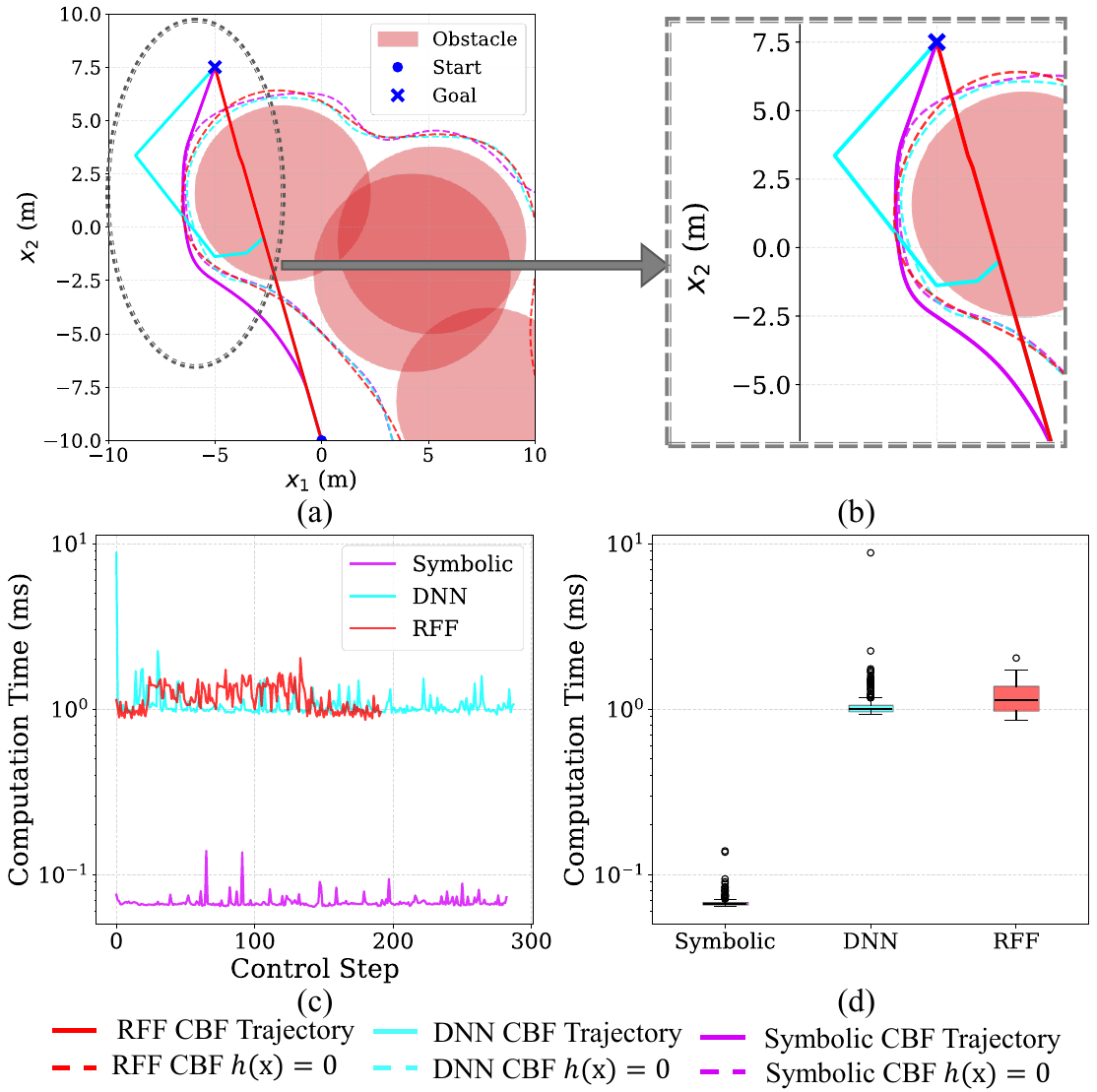}  
\caption{Simulation 1 results under a $1.0\,\mathrm{ms}$ computational deadline: (a) Trajectories generated by the symbolic CBF, DNN-CBF, and RFF-CBF controllers. (b) Enlarged view of the critical obstacle-avoidance region. (c) Computation time per control step on a logarithmic scale. (d) Box plots showing the distributions of computation times.}
\label{auv symbolic good}
\end{center}
\end{figure}

\subsection{Simulation 1: A Synthetic Navigation Environment}

To evaluate the proposed framework, we simulate a surface vessel using a single-integrator kinematic approximation (relative degree $m=1$). The robot dynamics are given by:
\begin{equation}
\dot{\mathbf{x}} = \mathbf{u},
\end{equation}
where $\mathbf{x} = [x_1, x_2]^{\top}$ is the two-dimensional position state and $\mathbf{u} = [u_1, u_2]^{\top}$ is the velocity control input.

The simulation workspace is a $20\,\mathrm{m} \times 20\,\mathrm{m}$ region containing overlapping circular obstacles that form complex restricted zones. We use an offline trajectory planner~\cite{karaman2011sampling} to collect a dense set of safe trajectories (Fig.~\ref{auv simulation} (a)).
Algorithm~\ref{alg:greedy_selection} reduces $X_{\mathcal{C}_s}$ to $X_{\mathcal{C}_s}^c$, which is shown alongside the labeled unsafe samples $X_{\mathcal{C}_u}$ in Fig.~\ref{auv simulation} (b). Table~\ref{tab:data_reduction} reports the reduction statistics.

The Transformer learning framework synthesizes a symbolic CBF from the reduced safe data and the unsafe dataset. For comparison, the DNN-CBF \cite{robey2020learning} and RFF-CBF \cite{robey2020learning} baselines are also trained, and their zero-level sets are plotted alongside that of the symbolic CBF in Fig.~\ref{auv simulation} (b). The zero-level set of the symbolic CBF closely captures the geometry of the empirical safe region. With the learned CBF incorporated into the controller, the vessel reaches the target state in closed loop, as shown in Fig.~\ref{auv simulation} (c). 
\begin{table}[htbp]
  \centering
  \caption{Simulation Quantitative Performance Comparison in Marine Environment (Mean $\pm$ Standard Deviation)}
  \label{tab:quantitative_comparison colav}
  
  \setlength{\tabcolsep}{3pt}
  \begin{tabular}{@{}lccc@{}}
  \toprule
  \multirow{2}{*}{\textbf{Method}} & \multicolumn{2}{c}{\textbf{Trajectory Length [m]}} & \multirow{2}{*}{\makecell{\textbf{Computation Time} \\ \textbf{[ms]}}} \\ \cmidrule(lr){2-3} 
  & \textbf{Simulation 2} & \textbf{Simulation 3} & \\ \midrule
  APF \cite{khatib1986real} & $2223.31 \pm 55.23$ & $1433.79 \pm 4.06$ & \textbf{0.065} $\pm$ \textbf{0.007} \\
  DNN-CBF \cite{robey2020learning} & $2130.97 \pm 6.67$ & $1401.58 \pm 2.72$ & $0.423 \pm 0.042$ \\
  RFF-CBF \cite{robey2020learning} & \textbf{2090.11} $\pm$ \textbf{5.46} & \textbf{1390.32} $\pm$ \textbf{2.15} & $0.404 \pm 0.05$ \\
  \rowcolor{gray!15} Symbolic CBF & 2122.59 $\pm$ 6.9 & 1401.73 $\pm$ 3.72 & 0.084 $\pm$ 0.032 \\ \bottomrule
  \end{tabular}
\end{table}
To assess geometric conservatism, we compare these results with those of the APF \cite{khatib1986real} baseline in Fig.~\ref{auv simulation} (d). This baseline uses bounding ellipses to represent the complex obstacles, enlarging the restricted regions and sacrificing the available safe workspace. In contrast, the controller using the learned symbolic CBF yields a shorter collision-free path to the target than the APF baseline.

Although these three learning-based methods achieve comparable geometric accuracy in approximating the safe set, an important advantage of the symbolic CBF is its computational efficiency during online control. To evaluate performance under a tight computation budget, we impose a $1.0\,\mathrm{ms}$ computational deadline for each control update. This setup represents the limited processing time available to a safety filter in resource-constrained systems and provides a stress test for high-frequency control. If a new control command is not computed within this deadline, the update is skipped, and the previously applied input is maintained using a zero-order hold (ZOH) until the next successful update.

Under relaxed timing constraints, all three learning-based CBF controllers produce collision-free trajectories in simulation, as shown in Fig.~\ref{auv simulation}. However, under the strict $1.0\,\mathrm{ms}$ deadline, the symbolic CBF controller produces a smooth, collision-free trajectory, whereas the DNN-CBF and RFF-CBF trajectories enter the obstacle regions, as shown in Fig.~\ref{auv symbolic good} (a)--(b). The computation-time results in Fig.~\ref{auv symbolic good} (c)--(d) help explain this difference. The symbolic CBF implementation typically takes approximately $0.07\,\mathrm{ms}$, meeting the deadline, while the tested DNN-CBF and RFF-CBF implementations typically take around $1.0$--$2.0\,\mathrm{ms}$. The observed collisions result from delayed obstacle-avoidance responses. When a computation deadline is missed, the control update is skipped, and the previously applied input is retained under the ZOH policy. These results highlight the importance of computational efficiency and timely control updates for maintaining safety under tight computation budgets.

\begin{figure}[!htbp]
    \centering
    
    \includegraphics[width=0.48\textwidth]{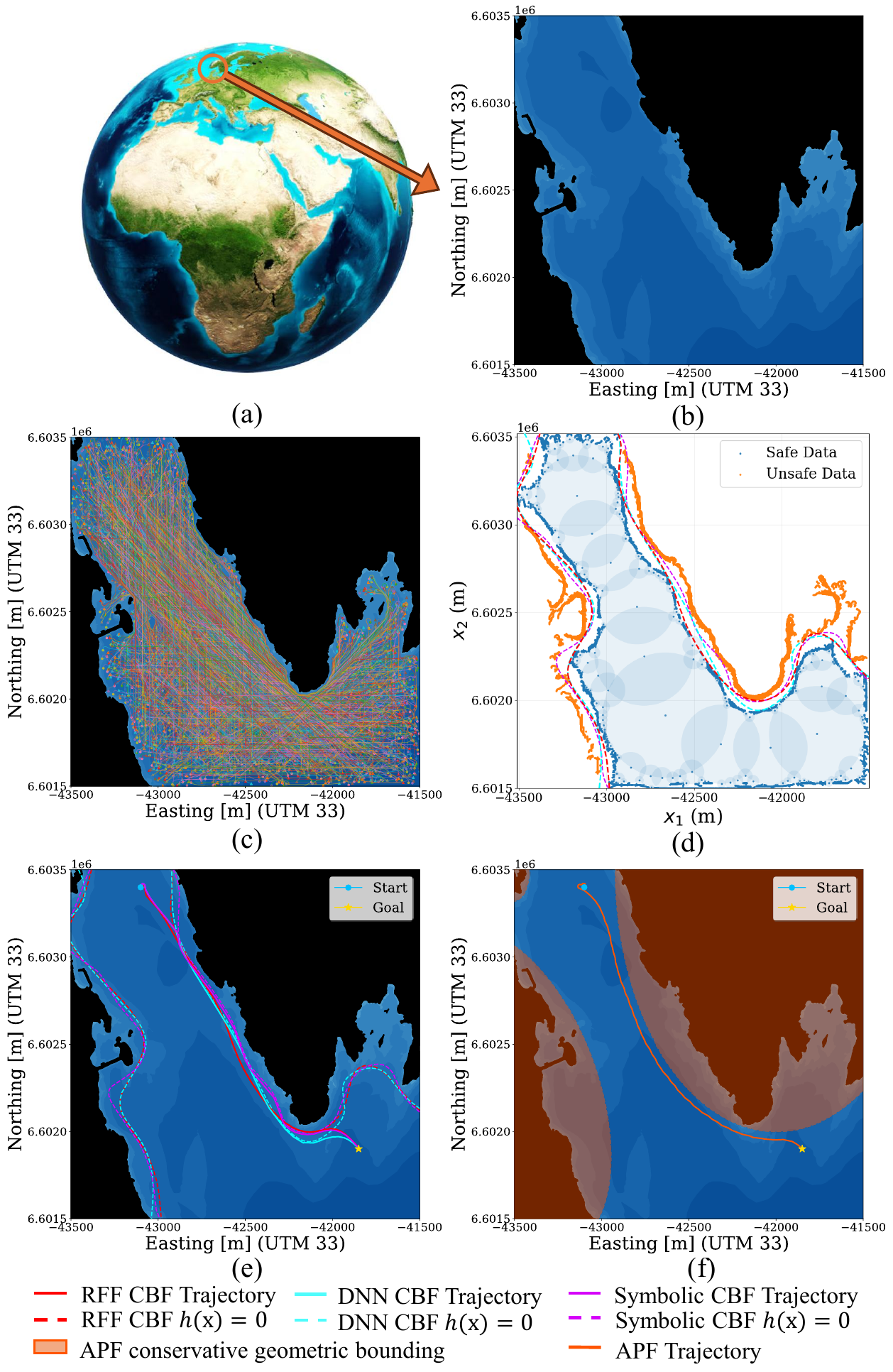}
    
    \caption{Simulation 2: Results in a maritime environment. (a) Geographical reference map highlighting the targeted operational sea area. (b) The navigable maritime region reconstructed using the learned CBF. (c) The original empirical safe dataset, comprising demonstration trajectories collected via trajectory planning. (d) Visualization of the data reduction process using Algorithm~\ref{alg:greedy_selection} and the resulting zero-level sets of the learned CBFs. (e) Comparison of the closed-loop trajectories governed by the proposed symbolic CBF versus the DNN-CBF and RFF-CBF baselines. (f) Conservative obstacle approximation utilizing geometric primitives (circles and ellipses) and the resulting closed-loop trajectory executed by the baseline APF method. }
    \label{colav_3 simulation}
\end{figure}

\begin{figure}[!htbp]
    \centering
    \includegraphics[width=0.48\textwidth]{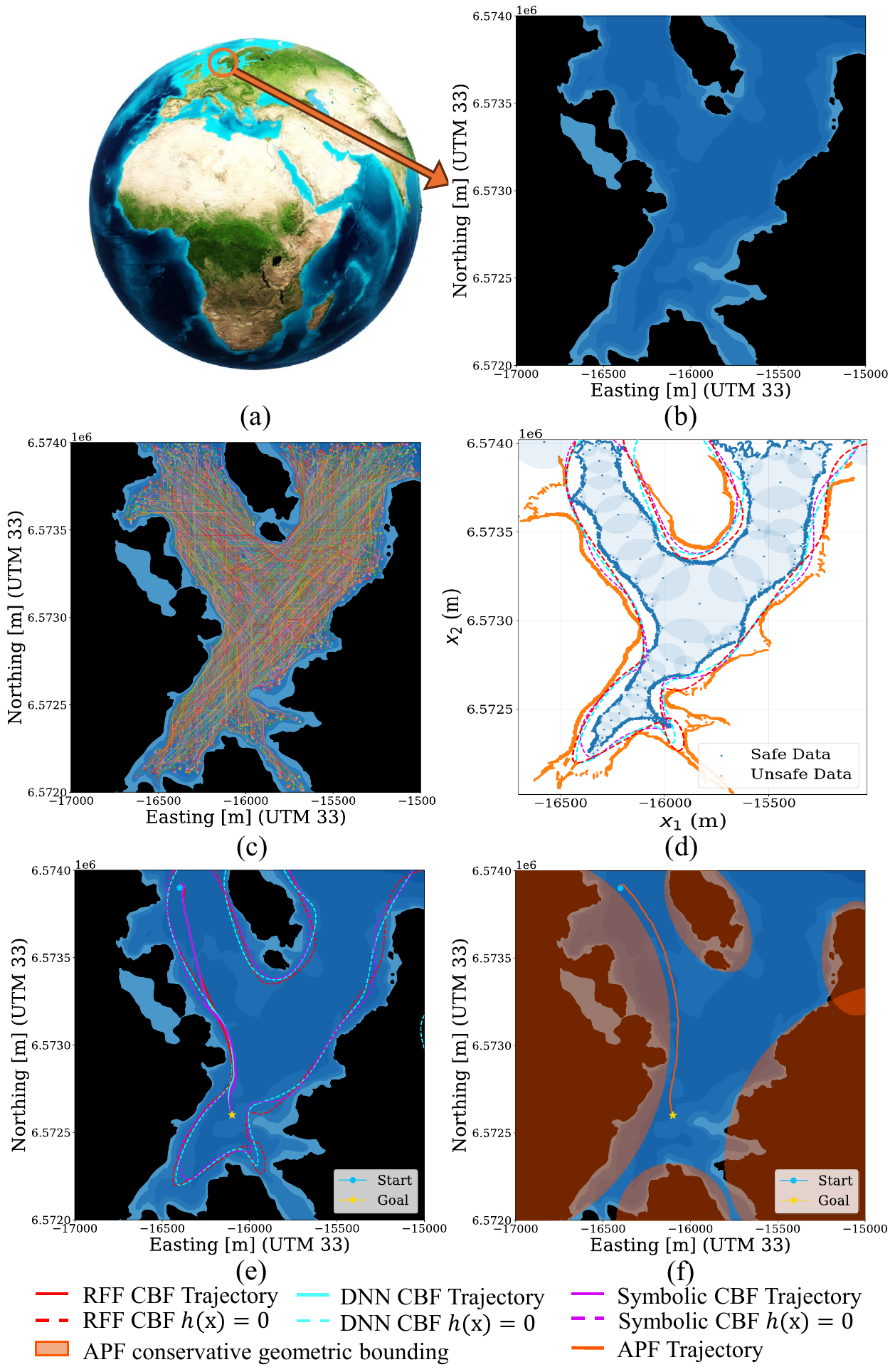}
    \caption{Simulation 3: Results in a maritime environment. The layout of panels (a)--(f) matches that in Fig.~\ref{colav_3 simulation}. These results further demonstrate the consistent non-conservatism and safe navigation of the proposed symbolic CBF when deployed across different geographical topologies. } 
    \label{colav_4 simulation}
\end{figure}

\subsection{Simulations 2 and 3: Realistic Maritime Environments}

To evaluate the proposed framework with more complex vessel dynamics, this subsection presents simulations using Fossen's unmanned surface vehicle (USV) model and considers safety constraints of order $m=2$.

\subsubsection{USV Kinematics and the 3-DOF Fossen Dynamics}
\label{subsec:fossen_model}

The planar motion of a USV is described by the three-degree-of-freedom (3-DOF) Fossen model~\cite{fossen2011handbook, yan2026self}. Let $\boldsymbol{\eta} = [x, y, \psi]^{\top}$ denote the position and heading in the earth-fixed frame, and let $\boldsymbol{\nu} = [u, v, r]^{\top}$ contain the body-fixed surge and sway velocities and the yaw rate. The kinematic and dynamic equations are given by:
\begin{subequations}
\begin{align}
    & \dot{\boldsymbol{\eta}} = \mathbf{R} (\psi) \boldsymbol{\nu}, \label{eq:kinematics} \\
    & \mathbf{M} \dot{\boldsymbol{\nu}} + \mathbf{C} (\boldsymbol{\nu})\boldsymbol{\nu} + \mathbf{D} (\boldsymbol{\nu})\boldsymbol{\nu} = \boldsymbol{\tau}, \label{eq:dynamics}
\end{align}
\end{subequations}
where $\mathbf{R} (\psi)\in\mathbb{R}^{3\times3}$ transforms body-fixed velocities into the earth-fixed frame. The inertia matrix $\mathbf{M}\in\mathbb{R}^{3\times3}$ includes rigid-body inertia and hydrodynamic added mass, with diagonal entries denoted by $m_{11}$, $m_{22}$, and $m_{33}$. The matrices $\mathbf{C} (\boldsymbol{\nu})$ and $\mathbf{D} (\boldsymbol{\nu})$ account for Coriolis and centripetal effects and hydrodynamic damping, respectively. The vector $\boldsymbol{\tau}\in\mathbb{R}^3$ contains the surge and sway forces and the yaw moment.  

Since the USV is underactuated, with $\boldsymbol{\tau}=[\tau_u,0,\tau_r]^T$ and no direct sway actuation (i.e., $\tau_v\equiv0$), the direct imposition of spatial safety constraints at the center of gravity may lead to a singular decoupling matrix and an ill-defined relative degree. We therefore introduce a structural transformation to address this issue before applying the proposed CBF framework.

\subsubsection{Look-Ahead Transformation and Control Affine Model}
\label{subsec:lookahead_model}

To address underactuation, we adopt a look-ahead point transformation \cite{fossen2003line}. We define a virtual reference point $P$ located at a distance $L>0$ ahead of the USV's center of gravity along its longitudinal axis:
\begin{equation}
\begin{bmatrix} x_p \\ y_p \end{bmatrix} = \begin{bmatrix} x + L \cos\psi \\ y + L \sin\psi \end{bmatrix}.
\end{equation}

The state vector associated with $P$ is defined as $\mathbf{z}=[x_p,y_p,v_x,v_y]^\top\in\mathbb{R}^4$, where $v_x=\dot{x}_p$ and $v_y=\dot{y}_p$. For this model, we approximate the heading angle and surge velocity from the look-ahead point velocities as $\psi\approx\operatorname{atan2} (v_y,v_x)$ and $u\approx v_x\cos\psi+v_y\sin\psi$, respectively.

For CBF synthesis, we use a simplified nominal model that retains the linear surge damping term $d_u u$ from $\mathbf{D} (\boldsymbol{\nu})\boldsymbol{\nu}$, where $d_u$ denotes the linear surge damping coefficient. The model also accounts for the effects of surge force and yaw moment on the acceleration of $P$. The resulting approximate control-affine dynamics in the earth-fixed frame are written as $\dot{\mathbf{z}}=f_z(\mathbf{z})+g_z(\mathbf{z})\mathbf{u}$:
\begin{equation}
\begin{bmatrix} \dot{x}_p \\ \dot{y}_p \\ \dot{v}_x \\ \dot{v}_y \end{bmatrix} = 
\underbrace{
\begin{bmatrix} 
v_x \\ 
v_y \\ 
-\frac{d_u u}{m_{11}} \cos\psi \\ 
-\frac{d_u u}{m_{11}} \sin\psi 
\end{bmatrix}
}_{f_z(\mathbf{z})}
+
\underbrace{
\begin{bmatrix} 
0 & 0 \\ 
0 & 0 \\ 
\frac{\cos\psi}{m_{11}} & -\frac{L \sin\psi}{m_{33}} \\ 
\frac{\sin\psi}{m_{11}} & \frac{L \cos\psi}{m_{33}} 
\end{bmatrix}
}_{g_z(\mathbf{z})}
\underbrace{
\begin{bmatrix} \tau_u \\ \tau_r \end{bmatrix}
}_{\mathbf{u}}.
\label{eq:affine_dynamics}
\end{equation}

For a position-dependent barrier candidate $h(x_p,y_p)$, the model in~\eqref{eq:affine_dynamics} gives $L_{g_z}h=\mathbf{0}$. We therefore use the second-order HOCBF condition.

\subsubsection{Simulations in Realistic Maritime Environments}

To evaluate the proposed control framework in realistic coastal environments, we use a high-fidelity vessel simulation environment \cite{tengesdal2023simulationdeep} incorporating real-world bathymetric and coastal map data. Rather than using artificial geometric obstacles, the simulations reproduce the geographical layout of a coastal region in Rogaland, Norway. We express the map data in Universal Transverse Mercator (UTM) coordinates and extract two $2000\,\mathrm{m} \times 2000\,\mathrm{m}$ local map areas to construct two scenarios featuring irregular waterways: Simulation 2 (Fig.~\ref{colav_3 simulation}) and Simulation 3 (Fig.~\ref{colav_4 simulation}). These scenarios capture the geometric complexity of the selected coastal environments and provide a realistic setting for evaluating the proposed safety controller.

To reconstruct the safe maritime regions, we generate empirical demonstrations using an offline trajectory planner, as shown in Fig.~\ref{colav_3 simulation} (c). These trajectories demonstrate safe motion but do not provide a formal guarantee of forward invariance. 

\begin{figure}[!htbp]
\begin{center}
\includegraphics[width=0.48\textwidth]{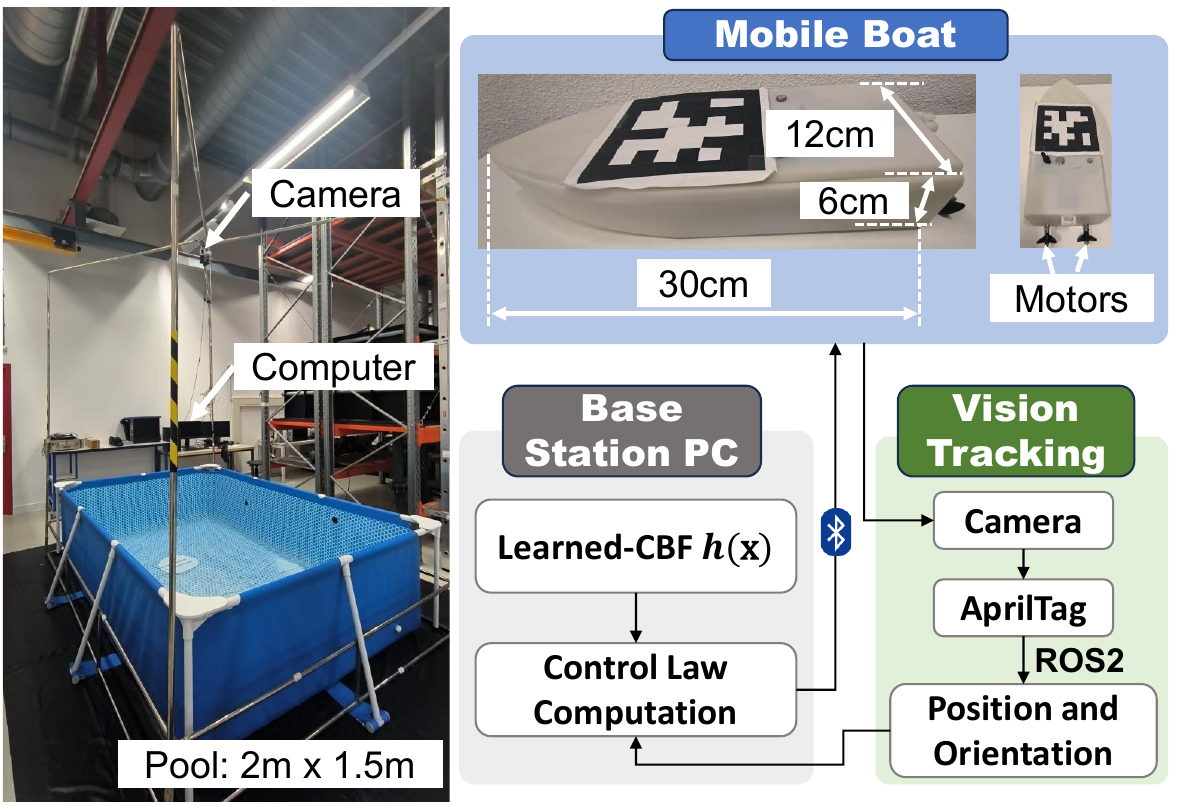}    
\caption{Hardware experimental platform and closed-loop system architecture. (Left) The indoor testing environment, featuring a $2\,\mathrm{m}\times1.5\,\mathrm{m}$ water pool and an overhead vision tracking system. (Right) The physical dimensions of the mobile boat and the data flow of the control system. The overhead camera captures the AprilTag to obtain the vessel's real-time position and orientation, which are then processed by the ground computer to compute control commands.} 
\label{experimental platform introduction}
\end{center}
\end{figure}

For Simulation~2, Fig.~\ref{colav_3 simulation} (d) shows the spatial distribution of the retained samples together with the zero-level sets of the learned CBFs. Table~\ref{tab:data_reduction} reports the reduction statistics. The zero-level set of the symbolic CBF closely follows the irregular geometry of the empirical safe region. With the learned symbolic CBF incorporated into the controller, the vessel reaches the goal from its initial state while avoiding the landmasses and shallow-water regions, as shown in Fig.~\ref{colav_3 simulation} (e). Although the DNN-CBF \cite{robey2020learning} and RFF-CBF \cite{robey2020learning} baselines also achieve safe closed-loop motion, their implementations require longer computation times during online control, as shown in Table~\ref{tab:quantitative_comparison colav}.

The zero-level set of the symbolic CBF closely follows the coastal geometry, allowing the vessel to navigate closer to shorelines within the learned safe region and make better use of the available waterways. In contrast, the APF \cite{khatib1986real} baseline conservatively approximates obstacles using overlapping geometric primitives, as shown in Fig.~\ref{colav_3 simulation} (f). These enlarged obstacle representations waste the available workspace and lead to longer detours. Consistent with this observation, Table~\ref{tab:quantitative_comparison colav} shows that the symbolic CBF controller produces shorter trajectories than the APF baseline.

Simulation~3 shows trends consistent with those of Simulation~2, as illustrated in Fig.~\ref{colav_4 simulation}. Together, these results demonstrate that the proposed approach achieves safe operation with low online computational cost, while making effective use of the available workspace and yielding a compact, explicit analytical certificate.

\begin{figure}[!htbp]
\begin{center}
\includegraphics[width=0.48\textwidth]{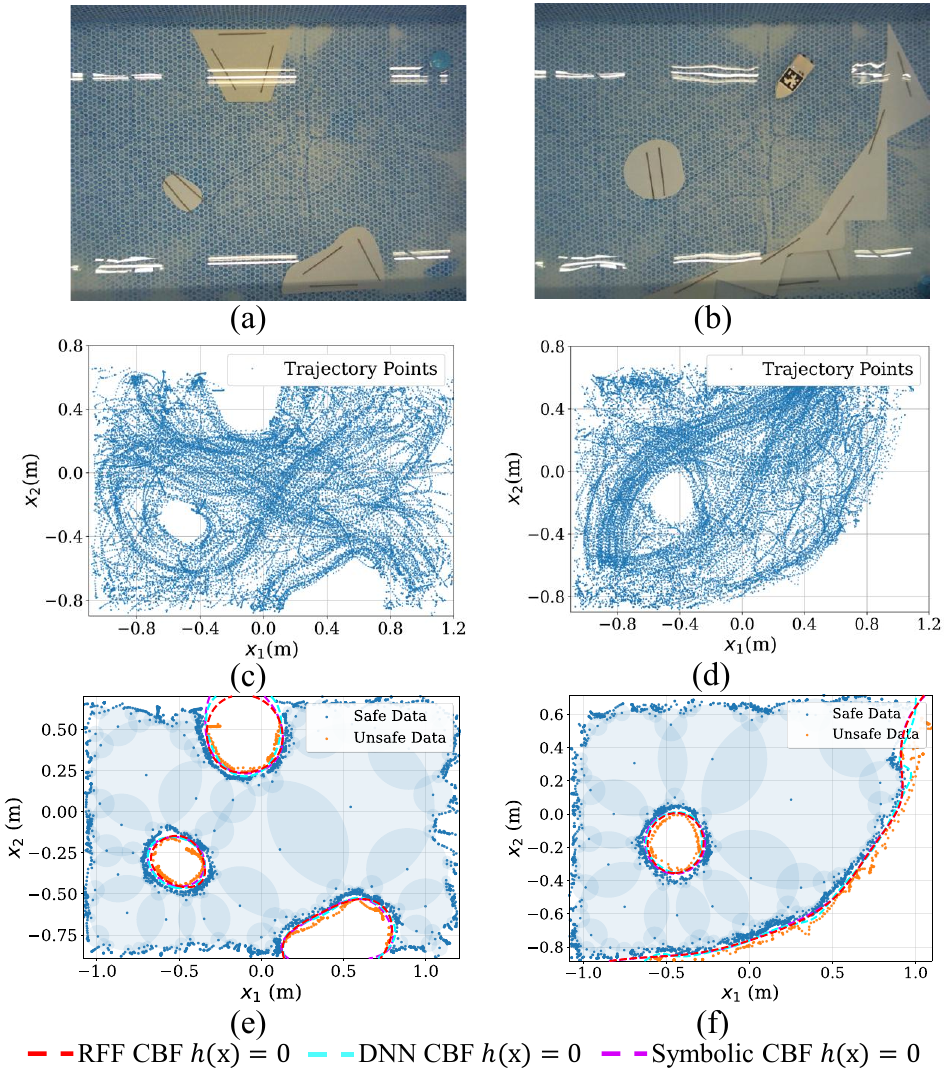}    
\caption{Experiments 1 and 2: CBF synthesis results for two experimental scenarios. (a)--(b) Overhead views of the obstacle configurations in the water pool. (c)--(d) Spatial distribution of the original empirical trajectory data. (e)--(f) Comparison of the zero-level sets $h(\mathbf{x})=0$ generated by the proposed Symbolic CBF and the baseline methods (DNN and RFF), plotted against the reduced datasets.} 
\label{Experimental CBF generation results}
\end{center}
\end{figure}

\begin{figure}[!htbp]
\begin{center}
\includegraphics[width=0.48\textwidth]{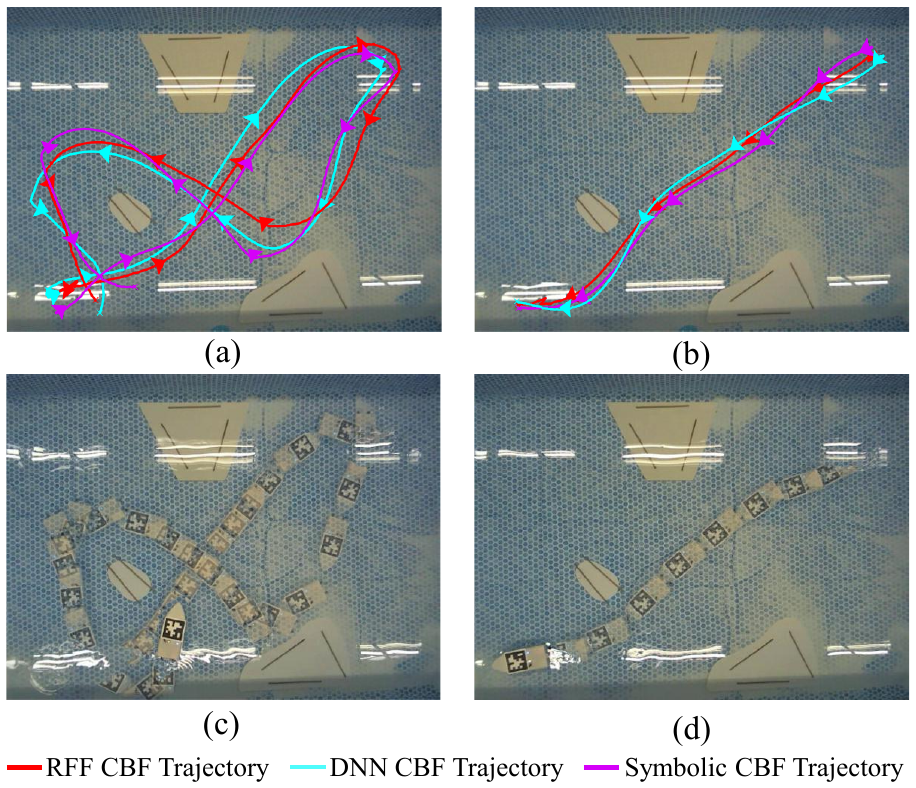}    
\caption{Experiment 1. (a)--(b) Straight-line and closed-path trajectories generated by the symbolic CBF, DNN-CBF, and RFF-CBF controllers. (c)--(d) Experimental snapshots of the corresponding trajectories executed using the proposed symbolic CBF controller.}
\label{Experiment1 control results}
\end{center}
\end{figure}

\begin{figure}[!htbp]
\begin{center}
\includegraphics[width=0.48\textwidth]{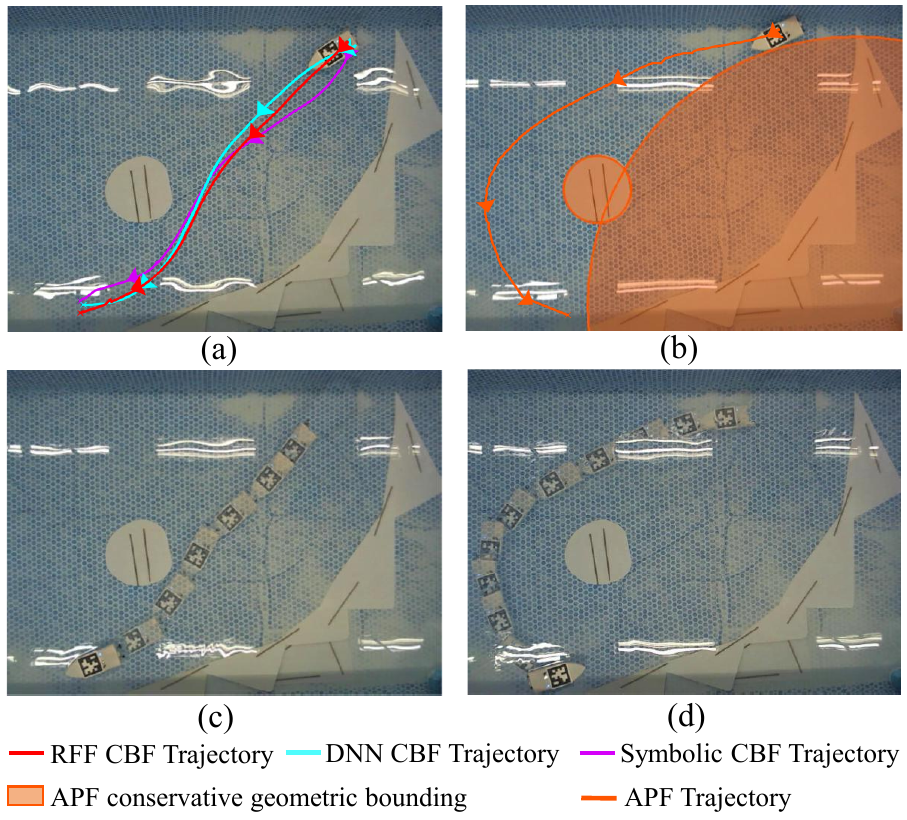}    
\caption{Experiment 2. (a) Trajectories generated by the learned CBF methods (Symbolic CBF, DNN-CBF, and RFF-CBF). (b) Trajectory generated by the baseline APF method. (c)--(d) Experimental snapshots of the trajectories executed using the symbolic CBF controller and the APF baseline, respectively.} 
\label{Experiment2 control results}
\end{center}
\end{figure}

\subsection{Experimental Validation}

To validate the proposed framework in practice, a lab-scale autonomous surface vessel is deployed in a $2 \mathrm{m} \times 1.5 \mathrm{m}$ pool, as shown in Fig.~\ref{experimental platform introduction}. An overhead camera equipped with the AprilTag visual fiducial system \cite{hu2023spontaneous, olson2011apriltag} is employed to track the position and orientation of the vessel in real time. The vessel's planar motion is described by the standard 3-DOF kinematic model:
\begin{equation}
\begin{aligned}
    \dot{x} &= u \cos \psi - v \sin \psi \\
    \dot{y} &= u \sin \psi + v \cos \psi \\
    \dot{\psi} &= r
\end{aligned}
\end{equation}
where $x,y\in\mathbb{R}$ are the earth-fixed position coordinates and $\psi\in\mathbb{R}$ is the yaw angle. 
\begin{table}[htbp]
  \centering
  \caption{Experimental quantitative comparison in Fig.~\ref{Experiment2 control results} (mean $\pm$ standard deviation)}
  \label{tab:quantitative_comparison}
  \begin{tabular}{@{}lcc@{}}
  \toprule
  \textbf{Method} & \textbf{Trajectory Length [m]} & \textbf{Computation Time [ms]} \\ \midrule
  APF \cite{khatib1986real} & $2.675 \pm 0.027$ & \textbf{0.018} $\pm$ \textbf{0.009} \\
  DNN-CBF \cite{robey2020learning} & $1.931 \pm 0.002$ & $1.096 \pm 0.307$ \\
  RFF-CBF \cite{robey2020learning} & \textbf{1.809} $\pm$ \textbf{0.015} & $0.904 \pm 0.391$ \\
  \rowcolor{gray!15} Symbolic CBF & 1.843 $\pm$ 0.009 & 0.169 $\pm$ 0.043 \\ \bottomrule
  \end{tabular}
  \label{experiment quantitative performance}
\end{table}
The variables $u$ and $v$ denote the body-fixed surge and sway velocities, respectively, and $r$ is the yaw rate. Consistent with our earlier theoretical framework, the look-ahead point method is also applied here to resolve underactuation and facilitate controller design. To construct the empirical dataset, safe demonstration trajectories are generated via a combination of manual teleoperation and offline planning algorithms.

This section evaluates the proposed approach in Experiment 1 and Experiment 2, whose physical setups are shown in Fig.~\ref{Experimental CBF generation results} (a) and (b), respectively. The original demonstration datasets are presented in Fig.~\ref{Experimental CBF generation results} (c)--(d). Algorithm~\ref{alg:greedy_selection} reduces the safe datasets, with the corresponding reduction statistics reported in Table~\ref{tab:data_reduction}. The reduced safe datasets, together with the unsafe samples, are then used in the Transformer learning framework to synthesize symbolic CBFs. Fig.~\ref{Experimental CBF generation results} (e)--(f) shows the spatial distribution of the reduced data alongside the resulting zero-level sets $h(\mathbf{x})=0$.

To evaluate the safety and real-time performance of the framework, the control laws derived from the learned CBFs are applied to the physical vessel to perform straight-line and closed-path trajectory tasks. 
\begin{table}[htbp]
\centering
\caption{Performance of the Data Reduction Strategy}
\label{tab:data_reduction}
\begin{tabular}{@{}l c c c@{}}
\toprule
\textbf{Scenario} & \textbf{$X_{\mathcal C_s}$ Size} & \textbf{$X_{\mathcal C_s}^c$ Size} & \textbf{Reduction Rate} \\ 
\midrule
Simulation 1        & 187,499 & 9,350  & 95.01\% \\ 
\addlinespace
Simulation 2      & 626,118 & 7,203  & 98.85\% \\ 
Simulation 3      & 306,318 & 11,123 & 96.37\% \\ 
\addlinespace
Experiment 1 & 34,010  & 3,147  & 90.75\% \\ 
Experiment 2 & 36,020  & 2,638  & 92.68\% \\ 
\bottomrule
\end{tabular}
\end{table}
Fig.~\ref{Experiment1 control results} (a) and (b) compare the trajectories generated by the proposed Symbolic CBF against the DNN-CBF and RFF-CBF baselines, while the corresponding time-lapse snapshots of the physical executions are shown in Fig.~\ref{Experiment1 control results} (c) and (d). Although obstacles are successfully avoided by all three methods in the reported experiments, their online computation times differ. As reported in Table~\ref{experiment quantitative performance}, the DNN-CBF \cite{robey2020learning} and RFF-CBF \cite{robey2020learning} implementations require longer computation times than the symbolic CBF implementation.

To further assess geometric conservatism, the symbolic CBF is compared with the APF baseline in a second experimental scenario, as shown in Fig.~\ref{Experiment2 control results}. In the APF implementation, obstacles are represented by conservative geometric bounds, indicated by the orange shaded regions in Fig.~\ref{Experiment2 control results} (b), which waste valuable navigable space and lead to longer detours. In contrast, the learned symbolic CBF closely follows the obstacle geometry, allowing tighter obstacle-avoidance maneuvers and better use of the available workspace, as shown in Fig.~\ref{Experiment2 control results} (a). The corresponding experimental snapshots are provided in Fig.~\ref{Experiment2 control results} (c)--(d). The trajectory lengths for all four methods are summarized in Table~\ref{experiment quantitative performance}, where the APF baseline has the longest mean trajectory. These experimental results demonstrate two advantages of the proposed symbolic CBF framework: lower online computational cost than the DNN-CBF \cite{robey2020learning} and RFF-CBF \cite{robey2020learning} baselines, and shorter trajectories than the APF baseline through a less conservative representation of obstacle geometry.

\subsection{Data Reduction Performance}

Table~\ref{tab:data_reduction} compares the sizes of the safe datasets before and after applying Algorithm~\ref{alg:greedy_selection}. Across Simulations~1--3 and Experiments~1--2, the algorithm reduces the number of safe samples by \textbf{90.75\%--98.85\%}. The retained samples are shown in Figs.~\ref{auv simulation} (b), \ref{colav_3 simulation} (d), \ref{colav_4 simulation} (d), and \ref{Experimental CBF generation results} (e)--(f).

\section{CONCLUSIONS}

This paper has presented a novel data-driven framework for synthesizing compact symbolic CBFs for safety-critical control. A sample-selection strategy with adaptive neighborhood inflation was developed to reduce the safe demonstration dataset while preserving the empirical safe region. Safety conditions over this region can be certified by satisfying the reduced constraints with radius-dependent Lipschitz margins. The reduced data were used within a Transformer learning framework to synthesize explicit, interpretable symbolic CBF expressions composed of RBF terms. The formulation supports HOCBF synthesis for safety constraints with higher relative degree. The framework was evaluated through lab-scale USV experiments and high-fidelity simulations using real-world maritime maps. The results demonstrate safe operation, lower online computational cost than the DNN-CBF and RFF-CBF baselines, and reduced geometric conservatism relative to the APF baseline. Overall, this work provides a data-driven framework for synthesizing compact symbolic CBFs, enabling computationally efficient safety control with reduced geometric conservatism and formal safety guarantees under the stated conditions.

\appendix[Implementation Details]
\label{app:implementation_details}

This appendix provides supplementary formulations and implementation details for symbolic CBF synthesis in Section~\ref{sec:symbolic_cbf_synthesis} and data collection in Section~\ref{Data Collection}.

\subsection{Dictionary Construction (Section~\ref{sec:symbolic_cbf_synthesis}, Phase~I)}
\label{app:candidate_dictionary}

Using all safe samples as candidate RBF centers would create a large dictionary with many closely spaced candidate centers. To reduce the number of candidates the Transformer needs to consider, we apply k-means clustering~\cite{lloyd1982least} to the safe dataset $X_{\text{raw}}$ and represent groups of nearby samples by $V$ spatial centroids, obtained by solving
\begin{equation}
\min_{\mathbf{c}_1,\ldots,\mathbf{c}_V\in\mathbb{R}^n}
\sum_{\mathbf{x}_i\in X_{\text{raw}}}
\min_{v\in\{1,\ldots,V\}}
\left\|\mathbf{x}_i-\mathbf{c}_v\right\|^2.
\label{eq:kmeans_centroids}
\end{equation}
Each sampled state is assigned to its nearest centroid. The resulting centroids form the dictionary $\mathcal{C}_{\mathrm{RBF}}$, and $\mathcal{M} (v)=\mathbf{c}_v$ maps each index $v\in\mathcal{V}$ to its candidate RBF center.

\subsection{Decoder-Only Architecture (Section~\ref{sec:symbolic_cbf_synthesis}, Phase~I)}
\label{app:decoder_architecture}

The decoder-only architecture is motivated by our fixed-scenario training setup. For each scenario, the Transformer learns an RBF-center selection policy through reward feedback, with the reduced safe state--input data $(X_{\mathcal{C}_s}^c,U_{\mathcal{C}_s}^c)$ and unsafe dataset $X_{\mathcal{C}_u}$ used for continuous parameter optimization and reward evaluation. Since the datasets remain fixed during training, sequence generation does not require conditioning on varying datasets, allowing us to omit a dataset encoder. This also avoids the quadratic attention cost that would arise from encoding all $N=|X_{\mathcal{C}_s}^c|$ samples using full self-attention for a fixed feature dimension. Under this training setup, new scenarios require retraining.

\subsection{Separation Regularization (Section~\ref{sec:symbolic_cbf_synthesis}, Phase~III)}
\label{app:separation_regularization}

To discourage the candidate CBF from collapsing to a constant function, the objective in~\eqref{eq:physics_reward} includes the separation term
\begin{footnotesize}
\begin{equation}
\mathcal{R}_{\text{sep}}
=
\left[
\frac{1}{|X_{\mathcal{C}_s}^c|}
\sum_{\mathbf{x}_i\in X_{\mathcal{C}_s}^c}\psi_0(\mathbf{x}_i)
-
\frac{1}{|X_{\mathcal{C}_u}|}
\sum_{\mathbf{x}_j\in X_{\mathcal{C}_u}}\psi_0(\mathbf{x}_j)
-
d_{\text{sep}}
\right]^-,
\label{eq:separation_regularizer}
\end{equation}
\end{footnotesize}
where $d_{\text{sep}}>0$ specifies the desired separation margin in function values. This term vanishes when the aggregate difference in function values reaches or exceeds $d_{\text{sep}}$.

\subsection{Risk-Seeking Policy Updates (Section~\ref{sec:symbolic_cbf_synthesis}, Phase~IV)}
\label{app:risk_seeking_updates}

Let $R_\alpha(\theta)$ denote the $(1-\alpha)$-quantile of the reward distribution under $\pi_\theta$, where $0<\alpha<1$. The risk-seeking objective focuses on high-reward sequences and is defined as~\cite{petersen2019deep}
\begin{equation}
J_{\text{risk}} (\theta;\alpha)
=
\mathbb{E}_{A_{\mathrm{seq}}\sim\pi_\theta}
\left[
R(A_{\mathrm{seq}})
\mid R(A_{\mathrm{seq}})\geq R_\alpha(\theta)
\right].
\label{eq:risk_seeking_objective}
\end{equation}

Under the regularity assumptions in~\cite{petersen2019deep}, the gradient is given by
\begin{equation}
\begin{aligned}
\nabla_\theta J_{\text{risk}} (\theta;\alpha)
&=
\mathbb{E}_{A_{\mathrm{seq}}\sim\pi_\theta}
\Big[
\big(R(A_{\mathrm{seq}})-R_\alpha(\theta)\big)\\
&\quad \cdot\nabla_\theta\log\pi_\theta(A_{\mathrm{seq}})
\;\Big|\;
R(A_{\mathrm{seq}})\geq R_\alpha(\theta)
\Big].
\end{aligned}
\label{eq:risk_seeking_gradient}
\end{equation}

For a batch of $N_{\text{seq}}$ sequences sampled from $\pi_\theta$, let $\widehat{R}_\alpha(\theta)$ denote the empirical $(1-\alpha)$-quantile of their rewards. Averaging over sequences satisfying $R(A_{\mathrm{seq},i})\geq\widehat{R}_\alpha(\theta)$ yields the estimator in~\eqref{eq:risk_gradient_estimator}.

\subsection{Post-Training Refinement (Section~\ref{sec:symbolic_cbf_synthesis}, Phase~V)}
\label{app:post_training_refinement}

Continuous parameter optimization during training is restricted to a limited number of gradient steps. After training, we select the candidate expression with the highest reward, corresponding to $A_{\mathrm{seq}}^*$. With its RBF centers $\mathbf{c}_k^*$ fixed, the continuous parameters are further optimized according to
\begin{equation}
(w_k^*, \gamma_k^*, b^*) = \arg\min_{w_k, \gamma_k, b} \mathcal{L}_{\text{CBF}}\left(h(\mathbf{x}; \mathbf{c}_k^*, w_k, \gamma_k, b)\right),
\label{eq:post_training_refinement}
\end{equation}
using a larger iteration budget than during training. Substituting the resulting parameters $(w_k^*,\gamma_k^*,b^*)$ into the RBF parameterization yields the final expression $h^*(\mathbf{x})$.

To reduce the risk of numerical instability in the continuous optimization of Phases III and V, the raw state data are preprocessed using standard Z-score normalization. This normalization must be accounted for when evaluating $h^*(\mathbf{x})$ and its derivatives in the physical state space.

\begin{algorithm}[htbp]
\caption{Boundary and Unsafe Data Generation}
\label{alg:safe2unsafe}
\begin{algorithmic}[1]
\Require Raw state--input datasets $(X_{\text{raw}},U_{\text{raw}})$,
         search step $\Delta s>0$, and threshold $N_{\text{th}}\in\mathbb{Z}_{\geq 2}$
\Ensure $X_{\mathcal{C}_u}$, $(X_{\mathrm{mid}},U_{\mathrm{mid}})$,
        $(X_{\mathcal{C}_s},U_{\mathcal{C}_s})$, and $\operatorname{bnd}(X_{\mathcal{C}_s})$
\State $X_{\mathcal{C}_u}\gets
       \Call{ExtractBoundary}{X_{\text{raw}},\Delta s,N_{\text{th}}}$
\State $X_{\mathrm{mid}}\gets X_{\text{raw}}\setminus X_{\mathcal{C}_u}$
\State $X_{\mathcal{C}_s}\gets X_{\mathrm{mid}}\setminus
       \Call{ExtractBoundary}{X_{\mathrm{mid}},\Delta s,N_{\text{th}}}$
\State $\operatorname{bnd}(X_{\mathcal{C}_s})\gets
       \Call{ExtractBoundary}{X_{\mathcal{C}_s},\Delta s,N_{\text{th}}}$
       \label{line:boundary point detection}
\State Form $U_{\mathrm{mid}}$ and $U_{\mathcal{C}_s}$ from the inputs paired
       with the states in $X_{\mathrm{mid}}$ and $X_{\mathcal{C}_s}$, respectively.
\State \Return $X_{\mathcal{C}_u}$, $(X_{\mathrm{mid}},U_{\mathrm{mid}})$,
       $(X_{\mathcal{C}_s},U_{\mathcal{C}_s})$, $\operatorname{bnd}(X_{\mathcal{C}_s})$
\Statex
\Function{ExtractBoundary}{$X,\Delta s,N_{\text{th}}$}
    \State Fit KDE on $X$ to obtain density $D$ and gradient $\nabla D$.
    \State $B\leftarrow\emptyset$.
    \For{each seed $\mathbf{x}_i\in X$ with $\|\nabla D(\mathbf{x}_i)\|>0$}
        \State $\mathbf{x}\leftarrow\mathbf{x}_i$, $\mathbf{v}_c\leftarrow-\nabla D(\mathbf{x}_i)/\|\nabla D(\mathbf{x}_i)\|$.
        \While{$|X\cap\mathcal{B} (\mathbf{x},\Delta s)|\geq N_{\text{th}}$}
            \State $\mathbf{x}\leftarrow\mathbf{x}+\Delta s\,\mathbf{v}_c$.
        \EndWhile
        \State $B\leftarrow B\cup\bigl(X\cap\mathcal{B} (\mathbf{x},\Delta s)\bigr)$.
    \EndFor
    \State \Return $B$.
\EndFunction
\end{algorithmic}
\end{algorithm}

\subsection{Data Collection (Section~\ref{Data Collection})}
\label{app:data_collection}

This subsection details the construction of $X_{\mathcal{C}_u}$, $(X_{\mathrm{mid}},U_{\mathrm{mid}})$, $(X_{\mathcal{C}_s},U_{\mathcal{C}_s})$, and $\operatorname{bnd}(X_{\mathcal{C}_s})$ from the demonstration datasets introduced in Section~\ref{Data Collection}.
In our framework, peripheral samples are conservatively labeled as unsafe to restrict the learned safe region. We extract these samples using kernel density estimation (KDE)~\cite{comaniciu2002mean}. After estimating the continuous density field $D(\mathbf{x})$, we iteratively propagate seed points selected from high-density regions along directions determined by the negative gradient $-\nabla D(\mathbf{x})$ at their initial locations. Propagation stops when the local sample count falls below a prescribed threshold $N_{\text{th}}$. The first extraction identifies $X_{\mathcal{C}_u}=\operatorname{bnd}(X_{\text{raw}})$, whose samples are conservatively labeled as unsafe. Removing these samples and their paired inputs yields $(X_{\mathrm{mid}},U_{\mathrm{mid}})$. The second extraction identifies the buffer samples $\operatorname{bnd}(X_{\mathrm{mid}})$, which are removed together with their paired inputs to obtain $(X_{\mathcal{C}_s},U_{\mathcal{C}_s})$. The third extraction identifies $\operatorname{bnd}(X_{\mathcal{C}_s})$, which is retained during data reduction. Algorithm~\ref{alg:safe2unsafe} details these steps. The threshold $N_{\text{th}}$ is chosen so that $\operatorname{bnd}(X_{\mathcal{C}_s})$ satisfies the distance-margin condition in Assumption~\ref{assum:ideal_boundary_thickness}.

\section*{ACKNOWLEDGMENT}

We thank the Center for Information Technology at the University of Groningen for providing access to the Hábrók high-performance computing cluster. The authors used OpenAI Codex to improve the grammar and readability of the manuscript and reviewed the resulting revisions.

\bibliographystyle{IEEEtran}  %
\bibliography{references}     %
\end{document}